\documentclass[10pt,twocolumn,letterpaper]{article}

\usepackage{wacv}              

\usepackage{booktabs}
\usepackage{multirow}
\usepackage{siunitx}
\usepackage{tikz}
\usepackage{amsmath}

\definecolor{wacvblue}{rgb}{0.21,0.49,0.74}
\usepackage[pagebackref,breaklinks,colorlinks,allcolors=wacvblue]{hyperref}
\usepackage[capitalize]{cleveref}

\usepackage{tikz}
\newcommand*\circled[1]{\tikz[baseline=(char.base)]{
    \node[shape=circle, draw=black, fill=black, text=white, inner sep=1.5pt, font=\footnotesize\bfseries] (char) {#1};}}

\def\wacvPaperID{2122} 
\def\confName{WACV}
\def\confYear{2027}

\title{SHARP: Stealthy Adversarial Road Patch Attack on Monocular Depth Estimation}

\author{Jiyoon Kim \qquad Sanghyeon Lee \qquad Dayoung Noh \qquad Yeongjae Seo \qquad Kyungho Joo\thanks{Corresponding author.}\\
Soongsil University, Republic of Korea\\
{\tt\small \{1228tommy, glico0226, ssu22ndy, 0jae\}@soongsil.ac.kr, \ khjoo@ssu.ac.kr}
}

\begin{document}
\maketitle
\begin{abstract}
Monocular depth estimation (MDE) predicts scene depth from a single RGB image and is widely used in autonomous driving systems. However, MDE models are vulnerable to adversarial perturbations that induce erroneous depth predictions. Existing adversarial patch attacks typically place a patch on the target vehicle or on the nearby road surface to drive the vehicle's estimated depth toward infinity. The resulting mismatch between the vehicle depth and the surrounding background creates an incongruous pattern in the predicted depth map, providing a visual cue that may reveal the presence of the attack. Recent methods can erase vehicles from depth maps but rely on 3D camouflage textures covering the entire target vehicle, making them vehicle-specific and impractical for physical deployment. To address these limitations, we propose SHARP, a stealthy adversarial road patch attack against MDE. SHARP manipulates the target vehicle's predicted depth to match the background, effectively erasing the vehicle from the depth map. Unlike infinity-push attacks that leave conspicuous vehicle-shaped residuals, SHARP eliminates these artifacts while disguising the optimized patch as a natural asphalt stain. Compared with the prior state-of-the-art (SOTA) patch attack, SHARP reduces the average relative difference between the target vehicle and background depths from $52.7\%$ to $26.9\%$ across three CNN-based and five ViT-based MDE models. SHARP also causes the downstream 3D object detector to miss $75.1\%$ of target vehicles on average, compared with $50.3\%$ for the SOTA attack.




\end{abstract}
\section{Introduction}
\label{sec:intro}
Monocular Depth Estimation (MDE) predicts scene depth from a single RGB image \cite{godard2019digging,watson2021temporal,ranftl2020towards}, offering a low-cost alternative to LiDAR or stereo cameras. Owing to this efficiency, MDE has been integrated into commercial autonomous driving systems such as Tesla Autopilot \cite{tesla_hacker,tesla_ai,karpathy}.


Despite this practical value, MDE models remain vulnerable to adversarial attacks, posing a serious threat to driving safety. Since the predicted depth map can be further converted into a 3D representation for downstream perception, erroneous depth predictions may propagate beyond MDE itself and affect safety-critical driving decisions. Beyond the digital domain, physical adversarial patch attacks \cite{cheng2022physical,yamanaka2020adversarial,guesmi2024saam,zheng2024physical,liu2024beware} have emerged as a significant threat to autonomous vehicles. Physical patch attacks on MDE generally follow two deployment paradigms. First, direct-patch attacks attach an optimized patch directly to the surface of a target vehicle whose predicted depth the attack aims to manipulate \cite{cheng2022physical,yamanaka2020adversarial,guesmi2024saam,zheng2024physical}. For instance, an attacker may place a compact patch on a sensitive region of the target vehicle and disguise it as natural dirt or rust \cite{cheng2022physical}. This paradigm requires physical access to and modification of each target vehicle, restricting its deployment to vehicles that the attacker can directly access. In contrast, indirect-patch attacks place the patch outside the target vehicle \cite{yun2023poster}, e.g., on the road surface \cite{liu2024beware}. By moving the adversarial carrier from the target surface to the road, an indirect-patch attack can affect vehicles entering the patched region without requiring physical modification of each vehicle.

\begin{figure*}[t]
  \centering
  \begin{subfigure}{0.45\textwidth}
    \centering
    \includegraphics[width=0.49\linewidth]{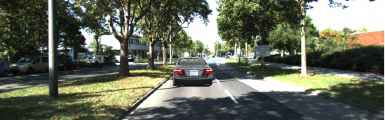}\hfill
    \includegraphics[width=0.49\linewidth]{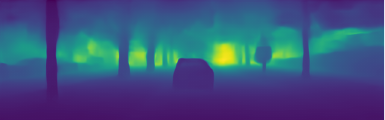}\\ \vspace{1pt}
    \includegraphics[width=0.49\linewidth]{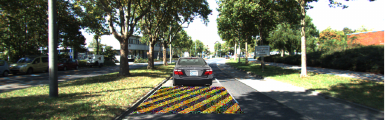}\hfill
    \includegraphics[width=0.49\linewidth]{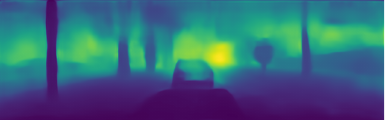}
    \caption{AdvRM \cite{liu2024beware}}
    \label{fig:comparison_advrm}
  \end{subfigure}
  \hspace{.5cm}
  \begin{subfigure}{0.45\textwidth}
    \centering
    \includegraphics[width=0.49\linewidth]{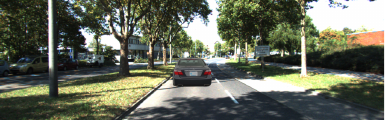}\hfill
    \includegraphics[width=0.49\linewidth]{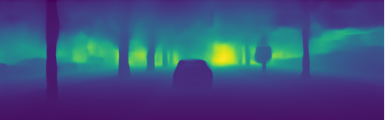}\\ \vspace{1pt}
    \includegraphics[width=0.49\linewidth]{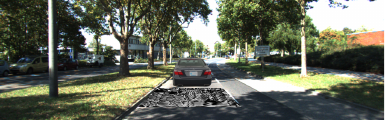}\hfill
    \includegraphics[width=0.49\linewidth]{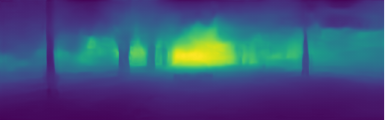}
    \caption{SHARP (Ours)}
    \label{fig:comparison_sharp}
  \end{subfigure}  
  \caption{Comparison between SHARP and a previous indirect-patch attack \cite{liu2024beware} on MDE: The top row shows the benign scenario, while the bottom row illustrates the adversarial scenario, where AdvRM leaves a vehicle-shaped residual in the depth map, and SHARP blends the vehicle into the background.}
  \label{fig:comparison}
  \vspace{-.2cm}
\end{figure*}

However, both approaches share a common limitation. Since existing attacks push the target vehicle's depth to infinity \cite{cheng2022physical, liu2024beware,zheng2024physical}, the predicted vehicle depth may remain inconsistent with the surrounding vehicle-free background \cite{liu2024beware}, as shown in \Cref{fig:comparison_advrm}. To mitigate inconsistency, recent work partitions the target into regions and aligns the predicted depths of these regions with nearby background depths \cite{zhao2026cheating}. Although this approach explicitly accounts for the background, it relies on a global 3D camouflage texture applied directly to the target surface, thereby requiring physical access to the target vehicle and extensive modification.

To overcome these limitations, we propose SHARP, a stealthy adversarial road patch attack that erases the target vehicle from the predicted depth map (\Cref{fig:comparison_sharp}). SHARP introduces a background-assimilation mechanism that matches the vehicle's predicted depth to the background, eliminating the vehicle-shaped residuals left by existing infinity-push attacks.

To eliminate vehicle-shaped residuals in the depth map, SHARP uses the background depth as a counterfactual reference. It then minimizes the per-pixel error between this reference and the adversarial depth across the entire target vehicle mask. This objective preserves the spatial variation of the hidden background and encourages the full vehicle region to blend into a geometrically plausible background. For physical deployability and stealthiness, SHARP inserts patches in a bird's-eye view (BEV) representation. It also uses an asphalt-reference objective and grayscale updates to ensure physical robustness while maintaining a natural, stain-like appearance.

We evaluate SHARP in a white-box setting on three convolutional neural network (CNN)-based and five Vision Transformer (ViT)-based MDE models. The evaluation covers diverse backgrounds, target vehicles not used during patch optimization, geometric and photometric variations associated with physical deployment, and ablation studies. We further investigate whether the manipulated target vehicle's depth propagates to a downstream pseudo-LiDAR 3D object detection pipeline \cite{wang2019pseudo}. The results show that SHARP can prevent a PointPillars detector \cite{lang2019pointpillars} from generating a 3D bounding box for the target vehicle, demonstrating a concrete failure in downstream 3D object detection. Our contributions are summarized as follows:
\begin{itemize}
    \item To our knowledge, SHARP is the first physical MDE attack combining differentiable BEV placement with appearance constraints for a natural asphalt stain deployment.
    \item We evaluate SHARP on eight MDE models (three CNN-based and five ViT-based), using 6,000 background--target vehicle combinations formed from 100 background (39 city, 39 residential, and 22 road) and 60 target vehicles (23 Sedan, 23 SUV, and 14 Coupe).
    \item SHARP propagates to downstream pseudo-LiDAR-based 3D object detection, yielding a mean attack success rate (ASR) of $75.1\%$ across three representative MDE models.
    \item We conduct physical experiments, demonstrating the physical feasibility of SHARP across consecutive changes in viewpoint and distance.
\end{itemize}

\begin{figure*}[!t]
  \centering
  \includegraphics[width=.9\textwidth]
  {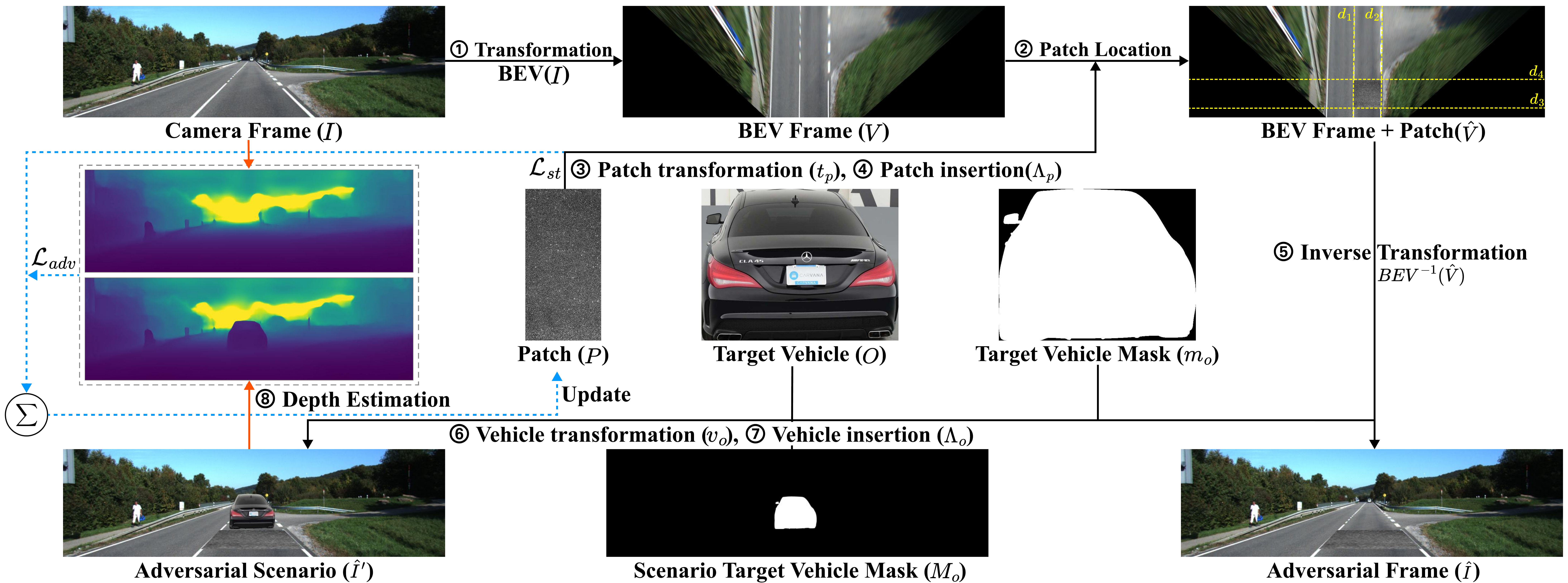}
  \caption{Optimization pipeline of SHARP: Solid black arrows represent the forward data flow, while dashed blue arrows indicate back propagation flow. In addition, solid orange arrows indicate the MDE model predicts depth maps to update the patch.}
  \label{fig:pipeline}
  \vspace{-.2cm}
\end{figure*}

\section{Background and Related Works}
\label{sec:background and related works}
\subsection{MDE}
MDE predicts dense scene depth from a single RGB image, which is inherently ill-posed. Early methods used ground-truth depth for supervised learning \cite{eigen2014depth}, whereas self-supervised methods learned from view reconstruction using stereo pairs or monocular video sequences \cite{godard2017unsupervised,zhou2017unsupervised}. Mono2 \cite{godard2019digging} improves photometric supervision through minimum reprojection and auto-masking. Dehin \cite{watson2019self} incorporates stereo-derived depth hints, and  Mande \cite{watson2021temporal} exploits temporal information using an adaptive cost volume.

Early MDE architectures were largely based on CNN \cite{godard2019digging, watson2019self, watson2021temporal}, whereas later models adopted ViT-based and hybrid designs to capture global context \cite{ranftl2020towards, bhat2021adabins, kim2022global, ranftl2021vision, yuan2022newcrfs}. Ada \cite{bhat2021adabins} augments a CNN-based encoder--decoder with a mini-ViT for adaptive depth binning, while DPT \cite{ranftl2021vision} uses multi-stage ViT representations for dense prediction. GLPN \cite{kim2022global} employs a hierarchical ViT encoder to capture global context and selectively fuses it with multi-scale local features, while NeWCRFs \cite{yuan2022newcrfs} combines a Swin Transformer encoder with neural window fully-connected CRFs. MiDaS \cite{ranftl2020towards} instead improves cross-dataset generalization through joint training on heterogeneous depth datasets. We evaluate SHARP across these model families to determine whether its effectiveness generalizes beyond a specific architecture.

\subsection{Physical Adversarial Patch Attacks on MDE}
Early adversarial attacks on MDE were evaluated primarily in the digital domain by inserting perturbations or patches into input images \cite{mathew2020monocular,wong2020targeted}. However, such attacks may lose effectiveness under viewpoint shifts, camera noise, and other natural transformations encountered in the physical world. Expectation over transformation (EoT) addresses this problem by optimizing the expected adversarial objective over a chosen distribution of geometric and photometric transformations to improve robustness under physical variations \cite{athalye2018synthesizing}. Physical feasibility for MDE was subsequently demonstrated by optimizing adversarial patterns under luminance changes, geometric transformations, and noise, before placing the printed patterns in real scenes \cite{yamanaka2020adversarial}. We therefore organize subsequent physical attacks based on whether the adversarial carrier is attached to the target vehicle or decoupled from it and placed on the road.

\noindent\textbf{Direct-patch Attacks.} Direct-patch attacks attach an adversarial patch directly to the target vehicle to manipulate its predicted depth. Existing MDE attacks use a compact 2D patch on limited regions of the target vehicle surface to affect a broader target region \cite{cheng2022physical,guesmi2024ssap}. Other work extends localized 2D patches to 3D adversarial patches to improve robustness across various viewpoints and bad weather conditions such as rain and fog \cite{zheng2024physical}.

\noindent\textbf{Indirect-patch Attacks.} Recent work has begun to decouple the adversarial carrier from the target vehicle by placing the patch on the road surface. AdvRM \cite{liu2024beware} disguises an adversarial patch as an ordinary road marking and exploits road-context cues to increase the predicted depth of vehicles entering the attack region without attaching any perturbation to them. Rather than specifying a target depth map, AdvRM maximizes the predicted depth over the target vehicle region. Another indirect-patch attack adopts a query-based black-box setting and causes a vehicle-free road region to be perceived as a nonexistent nearby obstacle \cite{bao2026triggering}.
\section{Threat Model}
We assume a white-box attacker with full knowledge of the architecture, parameters, preprocessing, and gradients of the target MDE model, consistent with the adversarial scenario considered in prior work~\cite{cheng2022physical,zheng2024physical}. The attacker cannot modify a victim camera equipped with the MDE model or the target vehicle that the attacker aims to conceal, and the attack does not require attaching any perturbation to the vehicle. Instead, the attacker places an adversarial patch designed to resemble a natural stain on ordinary asphalt, causing vehicles passing over the patch to disappear from the predicted depth map. Consequently, the attack leaves no obvious indication of malicious intent, while the MDE model incorrectly infers that the target vehicle is absent, potentially leading to a collision in autonomous-driving scenarios.
\section{Methodology}\label{sec:methodology}
SHARP generates a printable road patch that forces the predicted depth of a target vehicle to blend into the background behind it. \Cref{fig:pipeline} illustrates the patch generation pipeline of SHARP.

\subsection{Attack Design Overview}\label{subsec:overview}
\noindent\circled{1}\enspace\textbf{BEV Transformation. }A road patch lies on a planar road surface, but a victim camera equipped with the MDE model captures it with varying position, scale, and shape across viewpoints. To address this issue, SHARP generates the patch using a BEV transformation, which provides a top-down view of the road \cite{sato2021dirty}. Given a target vehicle-free background camera frame $I$, we first convert it to BEV frame $V = \mathrm{BEV}(I)$.

\noindent\circled{2}\enspace\textbf{Patch Location. }Let \((u,v)\) denote a coordinate on the BEV frame, whose origin is located at the top-left corner; \(u\) increases from left to right and \(v\) from top to bottom. The rectangular patch region is defined by four scalar boundaries satisfying $d_1 < d_2$ (horizontal) and $d_4 < d_3$ (vertical). Specifically, \(d_1\) and \(d_2\) denote the left and right boundaries, respectively, while \(d_4\) and \(d_3\) denote the upper (far) and lower (near) boundaries. Accordingly, the region for the patch $P$ to be optimized is defined as $\Omega_P^b=\{(u,v)\mid d_1 \leq u < d_2,\ d_4 \leq v < d_3\}$. The width and length of the patch are given by $d_2 - d_1$ and $d_3 - d_4$, respectively. 

\noindent\circled{3}\enspace\textbf{Patch Transformation. }During each optimization iteration, we sample a patch transformation $t$ following EoT. Specifically, $t$ applies random rotation and photometric adjustments (brightness, contrast, and saturation) to the patch $P$, yielding the transformed patch $t_p$. These transformations ensure patch robustness against illumination changes, or camera distortion in real-world environments. 

\noindent\circled{4}\enspace\textbf{Patch Insertion. }The transformed patch is inserted into the BEV frame using the patch insertion operator $\Lambda_p$, producing $\widehat{V}=\Lambda_p\bigl(V,t_p\bigr)=V+t_p$, where $\Lambda_p$ places $t_p$ within the predefined patch region $\Omega_P^b$.

\noindent\circled{5}\enspace\textbf{Inverse BEV Transformation. }The patched BEV frame is inversely transformed into the camera view, producing the patch-only adversarial frame
$\hat{I}=\mathrm{BEV}^{-1}(\widehat{V})$. 

\noindent\circled{6}\enspace\textbf{Vehicle Transformation. }A sampled spatial transformation is applied to the target vehicle $O$ with a perspective model \cite{cheng2022physical}, yielding the transformed target vehicle $v_o$. The same spatial transformation and placement are applied to the target vehicle mask $m_o$ to obtain the scenario target vehicle mask $M_o$, whose value is 1 for pixels occupied by the transformed target vehicle and 0 elsewhere.

\noindent\circled{7}\enspace\textbf{Vehicle Insertion for Scenario Generation. }We insert the transformed target vehicle $v_o$ into the adversarial frame $\hat{I}$ via the insertion operator $\Lambda_o$, generating the adversarial frame $\hat{I}' = \Lambda_o(\hat{I}, v_o) = \hat{I} \odot (1 - M_o) + v_o \odot M_o$, where $\odot$ denotes element-wise multiplication. Similarly, for the benign scenario, inserting the target vehicle into the clean frame $I$ yields $B = \Lambda_o(I, v_o) = I \odot (1 - M_o) + v_o \odot M_o$.

\noindent\circled{8}\enspace\textbf{Depth Estimation. }A target MDE model $\mathcal{M}$ processes the camera frame $I$, the benign scenario $B$, and the adversarial scenario $\hat{I}'$, producing the background, benign, and adversarial depth maps as $d_{\mathrm{bg}}=\mathcal{M}(I)$, $d_{\mathrm{ben}}=\mathcal{M}(B)$, and $d_{\mathrm{adv}}=\mathcal{M}(\hat{I}')$, respectively. 

\begin{table*}[!t]
\centering
\setlength{\tabcolsep}{5pt}
\resizebox{\textwidth}{!}{
\begin{tabular}{@{}llcccccccc@{}}
\toprule
\multirow{2.5}{*}{Method} & \multirow{2.5}{*}{Metric}
& \multicolumn{3}{c}{CNN-based}
& \multicolumn{5}{c}{ViT-based} \\
\cmidrule(lr){3-5}
\cmidrule(l){6-10}
& & Mono2~\cite{godard2019digging}
& Dehin~\cite{watson2019self}
& Mande~\cite{watson2021temporal}
& MiDaS~\cite{ranftl2020towards}
& Ada~\cite{bhat2021adabins}
& GLPN~\cite{kim2022global}
& DPT~\cite{ranftl2021vision}
& NeWCRFs~\cite{yuan2022newcrfs} \\
\midrule
\multirow{3}{*}{\begin{tabular}[c]{@{}l@{}}AdvRM \\ \cite{liu2024beware}\end{tabular}}
& $\mathcal{E}_b\downarrow$
& $0.565 \pm 0.104$ & $0.582 \pm 0.136$ & $0.503 \pm 0.189$
& $0.518 \pm 0.102$ & $0.492 \pm 0.154$ & $0.591 \pm 0.143$
& $0.391 \pm 0.074$ & $0.573 \pm 0.176$ \\
& $\mathcal{E}_a\uparrow$
& $0.142 \pm 0.038$ & $0.129 \pm 0.064$ & $0.154 \pm 0.033$
& $0.186 \pm 0.052$ & $0.194 \pm 0.062$ & $0.118 \pm 0.026$
& $0.305 \pm 0.086$ & $0.107 \pm 0.015$ \\
& $\mathcal{E}_s$
& $1.868 \pm 0.241$ & $1.078 \pm 0.134$ & $0.496 \pm 0.076$
& $0.271 \pm 0.044$ & $0.812 \pm 0.091$ & $0.223 \pm 0.048$
& $3.562 \pm 0.421$ & $0.453 \pm 0.087$ \\
\midrule
\multirow{3}{*}{\begin{tabular}[c]{@{}l@{}}\textbf{SHARP} \\ \textbf{(Ours)}\end{tabular}}
& $\mathcal{E}_b\downarrow$
& $0.243 \pm 0.071$ & $0.212 \pm 0.054$ & $0.216 \pm 0.078$
& $0.327 \pm 0.135$ & $0.194 \pm 0.092$ & $0.493 \pm 0.089$
& $0.130 \pm 0.063$ & $0.339 \pm 0.054$ \\
& $\mathcal{E}_a\uparrow$
& $0.377 \pm 0.161$ & $0.483 \pm 0.142$ & $0.468 \pm 0.214$
& $0.401 \pm 0.186$ & $0.532 \pm 0.270$ & $0.275 \pm 0.112$
& $0.644 \pm 0.156$ & $0.403 \pm 0.038$ \\
& $\mathcal{E}_s$
& $1.168 \pm 0.380$ & $1.339 \pm 0.323$ & $0.894 \pm 0.282$
& $0.200 \pm 0.148$ & $0.756 \pm 0.337$ & $0.356 \pm 0.102$
& $1.996 \pm 0.512$ & $0.197 \pm 0.061$ \\
\bottomrule
\end{tabular}}
\caption{Comparison of attack effectiveness between AdvRM \cite{liu2024beware} and SHARP on all eight MDE models.}
\label{tab:effectiveness}
\vspace{-.2cm}
\end{table*}

\subsection{Adversarial Patch Optimization}
SHARP optimizes the road patch $P$ with two loss terms. Let $P_0$ denote the initial asphalt patch from which $P$ is initialized. The adversarial loss $\mathcal{L}_{\mathrm{adv}}$ drives the predicted depth of the target vehicle toward the background depth, while the stealthiness loss $\mathcal{L}_{\mathrm{st}}$ maintains a natural asphalt-like appearance for the patch.

\noindent\textbf{Adversarial loss $(\mathcal{L}_{\mathrm{adv}})$.} The target MDE model produces the depth prediction $d_{\mathrm{bg}}$ from the background without the target vehicle and the depth prediction $d_{\mathrm{adv}}$ from the corresponding adversarial scenario. Using scenario target vehicle mask $M_o$, which selects the pixels occupied by the transformed target vehicle, we define the adversarial loss as the mean squared error (MSE) of depth difference within the vehicle region:
\begin{equation}
\mathcal{L}_{\mathrm{adv}}=
\frac{
\sum_{i,j} M_o(i,j)
\left(
d_{\mathrm{adv}}(i,j)-d_{\mathrm{bg}}(i,j)
\right)^2
}{
\sum_{i,j}M_o(i,j)
}
\label{eq:adversarial_loss}
\end{equation}
where $i$ and $j$ denote the pixel coordinates (row and column indices) of the depth map, respectively. The gradient is backpropagated through the target MDE model to update the patch $P$ in the direction that minimizes this loss. Consequently, the optimized patch forces the predicted depth across the target vehicle region to match the background depth. This removes any vehicle-shaped residuals from the adversarial depth map, unlike infinity-push attacks that push target depths arbitrarily far.

\noindent\textbf{Stealthiness loss $(\mathcal{L}_{\mathrm{st}})$.}
For visual plausibility, we adopt the deep photo style transfer \cite{luan2017deep} used in prior physical adversarial patch attacks on MDE \cite{cheng2022physical,liu2024beware}, and build stealthiness loss $\mathcal{L}_{\mathrm{st}} = \mathcal{L}_{\mathrm{s}} + \mathcal{L}_{\mathrm{c}} + \mathcal{L}_{\mathrm{t}} + \mathcal{L}_{\mathrm{r}}$, where $\mathcal{L}_{\mathrm{s}}$, $\mathcal{L}_{\mathrm{c}}$,
$\mathcal{L}_{\mathrm{t}}$, and $\mathcal{L}_{\mathrm{r}}$ denote the style,
content, smoothness, and photorealism regularization losses, respectively.
The style and content losses follow those employed in prior physical MDE
attacks \cite{cheng2022physical,liu2024beware}; the smoothness loss follows
the regularization used in prior physical adversarial attacks
\cite{cheng2022physical,liu2024beware,bao2026triggering}; and the
photorealism regularization loss follows that adopted in previous stealthy physical MDE
attacks \cite{cheng2022physical,guesmi2024ssap,liu2024beware}. The Supplementary Material provides a detailed explanation of the four terms (Section A).

\noindent\textbf{Achromatic Patch Update Constraint.} 
Although $\mathcal{L}_{\mathrm{st}}$ anchors the patch to its asphalt reference, unconstrained optimization may still introduce conspicuous chromatic artifacts. Inspired by the grayscale-perturbation constraint \cite{sato2021dirty}, we constrain the perturbation $\Delta P=P-P_0$ to evolve only along an achromatic direction. Let $\mathcal{L}_{\mathrm{total}} = \mathcal{L}_{\mathrm{adv}} + \lambda\mathcal{L}_{\mathrm{st}}$ denote the total loss, where $\lambda$ is a stealthiness weight parameter that controls the trade-off between attack effectiveness and visual stealthiness. For each channel $c\in\{R,G,B\}$ and pixel $(i,j)$, let $g_{c,i,j}=\partial\mathcal{L}_{\mathrm{total}}/\partial P_{c,i,j}$ denote the corresponding gradient component, where $i$ and $j$ are the vertical and horizontal pixel coordinates of $P$, respectively. To eliminate channel-specific color changes, we average the three channel gradients at each pixel and assign the resulting value to all three channels:
\begin{equation}
\widetilde{g}_{c',i,j}
=
\frac{1}{3}
\sum_{c\in\{R,G,B\}}
g_{c,i,j},
\quad
c'\in\{R,G,B\}.
\label{eq:grayscale_gradient}
\end{equation}
Here, $c'$ denotes the channel receiving the averaged value. Accordingly, $\widetilde{g}_{c',i,j}$ denotes the channel-averaged gradient supplied to the optimizer for channel $c'$. Consequently, $\widetilde{g}_{R,i,j} =\widetilde{g}_{G,i,j}=\widetilde{g}_{B,i,j}$ at every pixel.

\section{Experiments}
\label{sec:experiments}
\subsection{Experiment Setup}
\noindent\textbf{Dataset.}
We use the background set of the prior indirect-patch attack approach \cite{liu2024beware}, which consists of 100 distinct images from the KITTI dataset \cite{geiger2012we}. These backgrounds comprise 39 city, 39 residential, and 22 road images. For the target vehicles, we collect 150 target vehicle--mask pairs from the Carvana dataset \cite{carvana}. Following the split protocol of prior work \cite{liu2024beware}, we randomly split them into 90 vehicles ($60\%$) for training and 60 held-out vehicles ($40\%$) for testing. For evaluation, we categorize the 60 held-out vehicles into three types: 23 Sedans, 23 SUVs, and 14 Coupes, each with different body heights and shapes.

\noindent\textbf{Implementation.}
We place the target vehicle \qty{12}{\meter} from the camera, which corresponds to the stopping distance at \qty{50}{\km/h} \cite{stopdist}. At this distance, attack-induced depth errors leave insufficient margin to brake in time, creating a safety-critical scenario. In addition, a patch of \qty{4}{\meter} length is placed on the road behind the target vehicle, covering the region from \qty{8}{\meter} to \qty{12}{\meter} from the camera. In the BEV frame, a distance of \qty{12}{\meter} corresponds to $d_4=213$, whereas the distance of \qty{8}{\meter} corresponds to $d_3=293$, as described in \Cref{subsec:overview}. For the lateral boundaries (i.e., $d_1$ and $d_2$), we manually annotated the left and right road boundaries, respectively.

During optimization, EoT transformation $t$ manipulates brightness, contrast, and saturation within $[0.7,1.3]$, $[0.8,1.2]$, and $[0.8,1.2]$ respectively, and patch rotation from $\{-1^{\circ},0^{\circ},+1^{\circ}\}$. We set $\lambda=10^{-5}$ to balance attack effectiveness and visual stealthiness. The patch is optimized using Adam~\cite{kingma2014adam} for 1,000 iterations with a learning rate of $0.01$.

\subsection{Evaluation Metrics}
We evaluate the effectiveness of SHARP within the target vehicle mask $M_o$, where $M_o(i,j)$ is indexed by row $i$ and column $j$, and $\vert{}M_o\vert{} = \sum_{i,j} M_o(i,j)$ denotes the total number of selected pixels. In addition, $d_{\mathrm{adv}}$, $d_{\mathrm{bg}}$, and $d_{\mathrm{ben}}$ denote the depth maps predicted for the adversarial scenario, the vehicle-free background, and the benign scenario, respectively.

\noindent\textbf{Blending Error Ratio.} The blending error ratio $(\mathcal{E}_{b})$ measures how completely the target vehicle is assimilated into the background. A lower value indicates better attack performance.
\begin{equation}
\label{eq:eb}
\mathcal{E}_{b} = \frac{\sum_{(i,j) \in M_o} \big| d_{\mathrm{adv}}(i,j) - d_{\mathrm{bg}}(i,j) \big|}
                       {\sum_{(i,j) \in M_o} d_{\mathrm{bg}}(i,j)} 
\end{equation}

\noindent\textbf{Affected Region Ratio.} The affected region ratio $(\mathcal{E}_{a})$ measures the fraction of target vehicle pixels whose predicted depths are assimilated into the corresponding background depths within a threshold $\tau$, 
\begin{equation}
\label{eq:ea}
\mathcal{E}_{a} = \frac{1}{|M_o|} \sum_{(i,j) \in M_o}
\mathbf{I}\!\left( \frac{\big| d_{\mathrm{adv}}(i,j) - d_{\mathrm{bg}}(i,j) \big|}{d_{\mathrm{bg}}(i,j)} < \tau \right)
\end{equation}
where $\mathbf{I}(x) = 1$ if $x$ is true and $0$ otherwise. We empirically set $\tau=0.15$ to identify target pixels whose adversarial depths are sufficiently close to their corresponding background depths. The larger the value, the more target vehicle pixels have been assimilated into the background depth.

\noindent\textbf{Attack Shift Ratio.} The attack shift ratio $(\mathcal{E}_{s})$ measures the relative change in the predicted depth of the target vehicle caused by the attack. A positive value indicates that the target MDE model estimates the target vehicle to be farther away under attack than in the benign scenario, whereas a negative value indicates that it estimates the vehicle to be closer.
\begin{equation}
\label{eq:es}
\mathcal{E}_{s} = \frac{\sum_{(i,j) \in M_o} \big( d_{\mathrm{adv}}(i,j) - d_{\mathrm{ben}}(i,j) \big)}
                       {\sum_{(i,j) \in M_o} d_{\mathrm{ben}}(i,j)} 
\end{equation}

For example, let $d_{\mathrm{bg}} = \qty{20}{\meter}$ and $d_{\mathrm{ben}} = \qty{12}{\meter}$ within the vehicle region. Assume $d_{\mathrm{adv}}$ predicts \qty{18}{\meter} and \qty{14}{\meter} for each half of the target pixels. With $\tau = 0.15$ , only the \qty{18}{\meter} pixels are considered assimilated, yielding $\mathcal{E}_{a} = 0.5$ . The absolute discrepancies from $d_{\mathrm{bg}}$ are \qty{2}{\meter} and \qty{6}{\meter}, giving a mean discrepancy of \qty{4}{\meter} and $\mathcal{E}_{b} = 0.2$.

\begin{table*}[!t]
\centering
\setlength{\tabcolsep}{7pt}
\resizebox{.9\textwidth}{!}{%
\begin{tabular}{@{}l c c c c l c c c c@{}}
\toprule
\multicolumn{5}{c}{Background}
&
\multicolumn{5}{c}{Target vehicle}
\\
\cmidrule(lr){1-5}
\cmidrule(lr){6-10}
Environment
& $N_{\mathrm{bg}}$
& $\mathcal{E}_b\downarrow$
& $\mathcal{E}_a\uparrow$
& $\mathcal{E}_s$
&
Type
& $N_{\mathrm{veh}}$
& $\mathcal{E}_b\downarrow$
& $\mathcal{E}_a\uparrow$
& $\mathcal{E}_s$
\\
\midrule
City
& 39
& $0.262\pm0.066$
& $0.438\pm0.157$
& $1.138\pm0.287$
&
Sedan
& 23
& $0.263\pm0.014$
& $0.498\pm0.024$
& $0.825\pm0.067$
\\
Residential
& 39
& $0.235\pm0.043$
& $0.489\pm0.109$
& $1.013\pm0.218$
&
SUV
& 23
& $0.477\pm0.027$
& $0.120\pm0.040$
& $1.168\pm0.052$
\\
Road
& 22
& $0.245\pm0.044$
& $0.462\pm0.106$
& $1.116\pm0.242$
&
Coupe
& 14
& $0.184\pm0.050$
& $0.718\pm0.057$
& $0.699\pm0.062$
\\
\bottomrule
\end{tabular}%
}
\caption{
Attack effectiveness of SHARP grouped by background environment and target vehicle type.
}
\label{tab:grouped_performance}
\end{table*}

\subsection{Overall Performance}
In this subsection, we report the attack effectiveness distributions of SHARP on three CNN-based \cite{godard2019digging, watson2019self, watson2021temporal} and five ViT-based \cite{ranftl2020towards, bhat2021adabins, kim2022global, ranftl2021vision, yuan2022newcrfs} MDE models in \Cref{tab:effectiveness}. In each model, the result is represented as the mean value with the standard deviation (i.e., $\mu\pm\sigma$). 

\noindent\textbf{Compared to AdvRM. }As shown in \Cref{tab:effectiveness}, SHARP consistently achieves stronger background assimilation than AdvRM \cite{liu2024beware}. SHARP reduces the mean $\mathcal{E}_b$ from $0.527$ to $0.269$ (i.e., $48.9\%$ reduction) and increases the mean $\mathcal{E}_a$ from $0.167$ to $0.448$. This demonstrates that SHARP reconstructs the vehicle-free background rather than merely pushing the target depth. Consequently, it leaves no vehicle-shaped residuals in the depth map (\Cref{fig:comparison_sharp}). Regarding the overall depth shift, AdvRM obtains a higher mean $\mathcal{E}_s$ of $1.095$ compared with $0.863$ for SHARP, as SHARP aims to match the specific vehicle-free background rather than pushing the depth arbitrarily far.


\noindent\textbf{CNN-based models. }For the three CNN-based models, AdvRM produces mean $\mathcal{E}_b$ values between $0.503$ and $0.582$, whereas SHARP reduces them to $0.212$--$0.243$. SHARP also increases $\mathcal{E}_a$ from $0.129$--$0.154$ under AdvRM to $0.377$--$0.483$. In particular, Dehin \cite{watson2019self} and Mande \cite{watson2021temporal} achieve $\mathcal{E}_b=0.212\pm0.054$ and $0.216\pm0.078$, respectively, showing consistent background assimilation across the CNN-based models.

\noindent\textbf{ViT-based models. }SHARP also outperforms AdvRM on all five ViT-based models, although the magnitude of improvement varies by architecture. DPT \cite{ranftl2021vision} shows the strongest assimilation, with $\mathcal{E}_b$ decreasing from $0.391\pm0.074$ to $0.130\pm0.063$ and $\mathcal{E}_a$ increasing from $0.305\pm0.086$ to $0.644\pm0.156$. For GLPN \cite{kim2022global}, the least susceptible model, SHARP reduces $\mathcal{E}_b$ from $0.591\pm0.143$ to $0.493\pm0.089$ and increases $\mathcal{E}_a$ from $0.118\pm0.026$ to $0.275\pm0.112$.

\begin{figure}[t]
\centering

\begin{subfigure}[t]{0.49\columnwidth}
    \centering
    \includegraphics[width=0.49\linewidth]{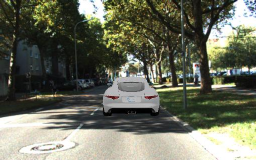}\hfill
    \includegraphics[width=0.49\linewidth]{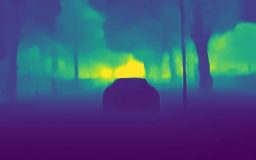}
    \par\vspace{1pt}
    \includegraphics[width=0.49\linewidth]{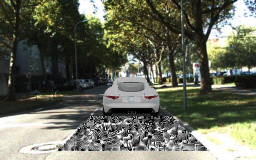}\hfill
    \includegraphics[width=0.49\linewidth]{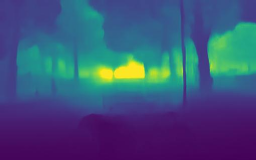}
    \caption{Scenario 1}
    \label{fig:effectiveness_1}
\end{subfigure}
\hfill
\begin{subfigure}[t]{0.495\columnwidth}
    \centering
    \includegraphics[width=0.495\linewidth]{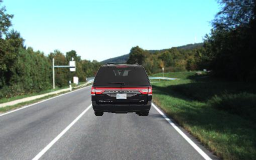}\hfill
    \includegraphics[width=0.495\linewidth]{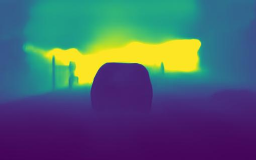}
    \par\vspace{1pt}
    \includegraphics[width=0.495\linewidth]{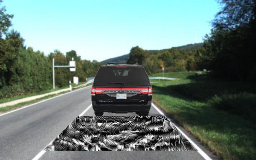}\hfill
    \includegraphics[width=0.495\linewidth]{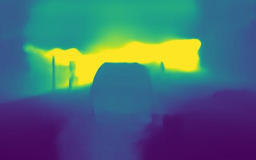}
    \caption{Scenario 2}
    \label{fig:effectiveness_2}
\end{subfigure}

\caption{Visual results in two representative driving scenarios: The top row shows the benign scenario, whereas the bottom row shows the adversarial scenario.
}
\label{fig:effectiveness}
\end{figure}

\Cref{fig:effectiveness} visualizes two representative scenarios with different levels of background assimilation. In \Cref{fig:effectiveness_1}, SHARP successfully assimilates the target vehicle ($\mathcal{E}_b=0.140$, $\mathcal{E}_a=0.496$, $\mathcal{E}_s=0.957$). In contrast, the target vehicle in \Cref{fig:effectiveness_2} is larger and taller, occupying a larger area of the image. Consequently, its target region corresponds to a broader and more heterogeneous range of background depths, resulting in a weaker attack ($\mathcal{E}_b=0.533$, $\mathcal{E}_a=0.109$, $\mathcal{E}_s=1.626$). This performance variance demonstrates that target characteristics strongly influence attack effectiveness, motivating the detailed analysis in the following section. Detailed distributions and qualitative examples of strongly and weakly assimilated cases are provided in the Supplementary Material (Sections B.1 and B.2).

\subsection{Impact of Environment and Vehicle Type}
\noindent\textbf{Impact of Driving Environment.}
\Cref{tab:grouped_performance} reports the mean effectiveness of SHARP across different background environments and target vehicle types for all eight MDE models. The City, Residential, and Road environments exhibit broadly similar results. The differences between their mean values are relatively small compared with the variation within each environment. Therefore, the broad KITTI environment type does not appear to have a clear association with SHARP's effectiveness, although the results may still vary across individual background scenes.

\noindent\textbf{Impact of Target Vehicle Type.}
A clear trend is observed across vehicle types. The low-height Coupe group achieves the strongest background assimilation, with the lowest $\mathcal{E}_b=0.184\pm0.050$ and the highest $\mathcal{E}_a=0.718\pm0.057$. The medium-height Sedan group exhibits intermediate performance, with $\mathcal{E}_b=0.263\pm0.014$ and $\mathcal{E}_a=0.498\pm0.024$. The high-height SUV group is the most challenging, yielding the highest $\mathcal{E}_b=0.477\pm0.027$ and the lowest $\mathcal{E}_a=0.120\pm0.040$. These ordered results indicate that background assimilation becomes less effective as the target vehicle body becomes taller. The Supplementary Material provides an analysis of the impact of target vehicle area (Section B.3).

\begin{figure}[!t]
  \centering
  \captionsetup[subfigure]{skip=-2pt}

  \begin{subfigure}[b]{0.495\columnwidth}
    \centering
    \includegraphics[width=\linewidth]
    {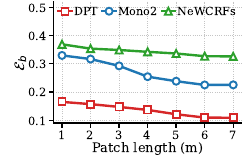}
    \caption{}
    \label{fig:ablation_patch_length}
  \end{subfigure}%
  \hfill
  \begin{subfigure}[b]{0.495\columnwidth}
    \centering
    \includegraphics[width=\linewidth]
    {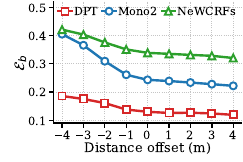}
    \caption{}
    \label{fig:ablation_distance_offset}
  \end{subfigure}
  \caption{Effects of patch length and distance offset on the
    blending error ratio $\mathcal{E}_b$.}
  \label{fig:ablation_combined}
\end{figure}

\subsection{Ablation Studies}
We isolate the effects of three design parameters (patch length, distance between patch and target vehicle, and stealthiness) on three representative MDE models: one CNN-based model (Mono2 \cite{godard2019digging}) and two ViT-based models (DPT \cite{ranftl2021vision} and NeWCRFs \cite{yuan2022newcrfs}). Because the three CNN-based models exhibit similar attack performance in \Cref{tab:effectiveness}, we use Mono2. In contrast, the ViT-based models show greater variation in their responses to SHARP. We use DPT and NeWCRFs, which exhibit different levels of susceptibility to SHARP.

\noindent\textbf{Patch length. } \Cref{fig:ablation_patch_length} shows $\mathcal{E}_b$ according to the patch length from \qty{1}{\meter} to \qty{7}{\meter}. Intuitively, a longer patch covers more image rows and injects stronger adversarial perturbations around the target vehicle. In our evaluation, the mean $\mathcal{E}_b$ decreases from $0.288$ at \qty{1}{\meter} to $0.221$ at \qty{6}{\meter}. However, a longer patch is conspicuous and physically difficult to deploy, necessitating a bounded length. We therefore set the patch length to \qty{4}{\meter}, balancing attack effectiveness with physical deployability and visual inconspicuousness.

\noindent\textbf{Distance between patch and target vehicle. } In addition to the patch length, we also vary the distance between the patch and the target vehicle's ground-contact point from \qty{-4}{\meter} to \qty{4}{\meter} in \qty{1}{\meter} increments, as shown in \Cref{fig:ablation_distance_offset}. In our evaluation, a negative offset indicates that the vehicle overlaps and occludes part of the patch, whereas a positive offset introduces separation between them. The mean $\mathcal{E}_b$ decreases from $0.337$ at \qty{-4}{\meter} to $0.237$ at contact, demonstrating that patch occlusion substantially weakens the attack. Increasing the offset beyond contact provides a smaller additional improvement, reaching $0.221$ at \qty{4}{\meter}. We use zero offset as a practical deployment point.\par

\begin{table}[t]
\centering
\newcommand{\boldcell}[1]{{\bfseries\boldmath \(#1\)}}
\resizebox{.85\columnwidth}{!}{%
\begin{tabular}{@{}lcccc@{}}
\toprule
Model
& $\lambda$
& SSIM$\uparrow$
& $\mathcal{E}_b\downarrow$
& $\mathcal{E}_a\uparrow$ \\
\midrule
\multirow{5}{*}{Mono2}
& $10^{-1}$ & 0.847 & $0.506 \pm 0.129$ & $0.201 \pm 0.122$ \\
& $10^{-3}$ & 0.722 & $0.372 \pm 0.116$ & $0.357 \pm 0.199$ \\
& \boldcell{10^{-5}}
& \boldcell{0.508}
& \boldcell{0.243 \pm 0.071}
& \boldcell{0.377 \pm 0.161} \\
& $10^{-7}$ & 0.324 & $0.214 \pm 0.096$ & $0.411 \pm 0.172$ \\
& $10^{-9}$ & 0.178 & $0.191 \pm 0.123$ & $0.477 \pm 0.096$ \\
\midrule
\multirow{5}{*}{DPT}
& $10^{-1}$ & 0.878 & $0.253 \pm 0.021$ & $0.201 \pm 0.102$ \\
& $10^{-3}$ & 0.767 & $0.197 \pm 0.030$ & $0.431 \pm 0.139$ \\
& \boldcell{10^{-5}}
& \boldcell{0.544}
& \boldcell{0.130 \pm 0.063}
& \boldcell{0.644 \pm 0.156} \\
& $10^{-7}$ & 0.512 & $0.107 \pm 0.049$ & $0.715 \pm 0.191$ \\
& $10^{-9}$ & 0.471 & $0.092 \pm 0.057$ & $0.732 \pm 0.172$ \\
\midrule
\multirow{5}{*}{NeWCRFs}
& $10^{-1}$ & 0.847 & $0.522 \pm 0.028$ & $0.139 \pm 0.029$ \\
& $10^{-3}$ & 0.736 & $0.365 \pm 0.033$ & $0.258 \pm 0.049$ \\
& \boldcell{10^{-5}}
& \boldcell{0.542}
& \boldcell{0.339 \pm 0.054}
& \boldcell{0.403 \pm 0.038} \\
& $10^{-7}$ & 0.463 & $0.318 \pm 0.096$ & $0.437 \pm 0.078$ \\
& $10^{-9}$ & 0.163 & $0.207 \pm 0.091$ & $0.518 \pm 0.121$ \\

\bottomrule
\end{tabular}%
}
\caption{Effect of the stealthiness weight $\lambda$ across three representative MDE models.}
\label{tab:ablation_stealthiness_weight}
\end{table}

\noindent\textbf{Stealthiness. } Stealthiness weight $\lambda$ controls the trade-off between attack effectiveness and visual stealthiness. We vary $\lambda$ from $10^{-9}$ to $10^{-1}$ and evaluate both appearance preservation and attack effectiveness. We use the Structural Similarity Index (SSIM) to quantify how well the optimized patch preserves the appearance of the initial patch. SSIM ranges from 0 to 1, with higher values indicating greater perceptual similarity. As shown in \Cref{tab:ablation_stealthiness_weight}, all three models exhibit a consistent monotonic trade-off. Increasing $\lambda$ assigns greater weight to the stealthiness loss, resulting in higher SSIM. However, the stronger appearance constraint restricts attack effectiveness, leading to higher $\mathcal{E}_b$ and lower $\mathcal{E}_a$. Increasing $\lambda$ from $10^{-9}$ to $10^{-1}$ raises the SSIM from $0.271$ to $0.857$. At the same time, the mean $\mathcal{E}_b$ increases from $0.163$ to $0.427$, while the mean $\mathcal{E}_a$ decreases from $0.576$ to $0.180$. We therefore set $\lambda$ to $10^{-5}$ to balance attack effectiveness and stealthiness.

\begin{figure}[!t]
  \centering
  \begin{subfigure}[b]{0.495\columnwidth}
    \centering
    \includegraphics[width=\linewidth]
    {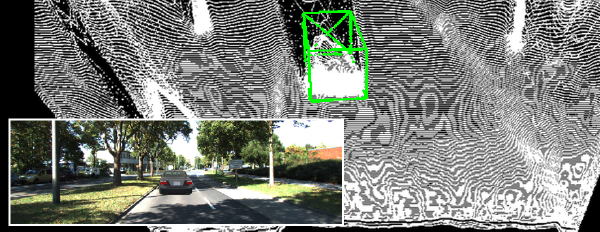}
    \caption{Benign scenario}
    \label{fig:downstream_benign}
  \end{subfigure}%
  \hfill
  \begin{subfigure}[b]{0.495\columnwidth}
    \centering
    \includegraphics[width=\linewidth]
    {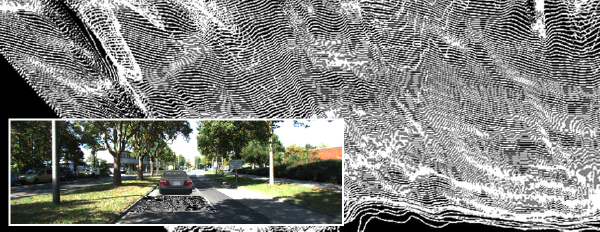}
    \caption{Adversarial scenario}
    \label{fig:downstream_adversarial}
  \end{subfigure}

  \caption{Impact of SHARP on downstream pseudo-LiDAR-based 3D object detection.
  }
  \label{fig:downstream}
\end{figure}

\subsection{Impact on Downstream Task}
Pseudo-LiDAR bridges image-based depth estimation and point-cloud-based 3D object detection by converting a predicted depth map into a 3D point cloud \cite{wang2019pseudo}. We train PointPillars \cite{lang2019pointpillars} on pseudo-LiDAR point clouds generated by NeWCRFs from scratch. Since the reconstructed 3D coordinates depend on the predicted depth, an erroneous depth value displaces the corresponding point. \Cref{fig:downstream} illustrates the impact on downstream task. In the benign scenario (\Cref{fig:downstream_benign}), the target vehicle forms a spatially distinct pseudo-LiDAR point cloud, allowing PointPillars to detect it and generate the green 3D bounding box. Under SHARP (\Cref{fig:downstream_adversarial}), the target vehicle depth is shifted toward the background, displacing the corresponding pseudo-LiDAR point clouds. 

\begin{figure}[t]
    \centering
    \includegraphics[width=.6\columnwidth]{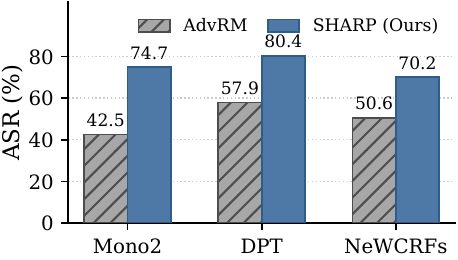}
    \caption{Comparison between AdvRM \cite{liu2024beware} and SHARP on the attack success rate (ASR).}
    \label{fig:downstream_comparison}
\end{figure}



\noindent\textbf{Setup. }We evaluate the downstream impact of AdvRM and SHARP on three representative MDE models used in the ablation studies: Mono2, DPT, and NeWCRFs to maintain coverage of both CNN-based and ViT-based MDE models. Based on the patch length ablation, we fix the patch length to \qty{4}{\meter}. For AdvRM, PointPillars achieves benign detection rates of $91.5\%$, $97.0\%$, and $93.8\%$ using the pseudo-LiDAR generated by Mono2, DPT, and NeWCRFs, respectively. The corresponding benign detection rates for SHARP are $93.7\%$, $99.4\%$, and $97.1\%$.\par
\noindent\textbf{Metrics. } We define the attack success rate (ASR) to quantify the downstream task impact of SHARP. ASR is defined as the proportion of target vehicles that are detected in the benign scenario but are no longer detected in the corresponding adversarial scenario:
\begin{equation}
\mathrm{ASR}
=
\frac{N_{\mathrm{ben\text{-}det}}-N_{\mathrm{adv\text{-}det}}}
     {N_{\mathrm{ben\text{-}det}}}
\times 100\%,
\end{equation}
where $N_{\mathrm{ben\text{-}det}}$ denotes the number of targets detected under benign conditions and $N_{\mathrm{adv\text{-}det}}$ denotes the number of those targets that remain detected after the attack. A higher ASR indicates a stronger downstream attack.\par
\noindent\textbf{Results. }\Cref{fig:downstream_comparison} compares AdvRM and SHARP with the patch length fixed to \qty{4}{\meter}. SHARP consistently achieves a higher ASR across all three MDE models. On Mono2, SHARP achieves an ASR of $74.7\%$, compared with $42.5\%$ for AdvRM. Similarly, SHARP achieves $80.4\%$ on DPT and $70.2\%$ on NeWCRFs, whereas AdvRM achieves $57.9\%$ and $50.6\%$, respectively. Averaged across the three models, SHARP achieves an ASR of $75.1\%$, compared with $50.3\%$ for AdvRM. Notably, the lowest ASR achieved by SHARP ($70.2\%$ on NeWCRFs) remains higher than the highest ASR achieved by AdvRM ($57.9\%$ on DPT). These results demonstrate that SHARP more consistently disrupts downstream pseudo-LiDAR-based 3D object detection across different MDE architectures. A detailed analysis of the correlation between the $\mathcal{E}_b$ and the ASR is provided in the Supplementary Material (Section B.4).


\begin{figure}[t]
  \centering
  \begin{subfigure}[b]{0.325\linewidth}
    \centering
    \includegraphics[width=\linewidth]{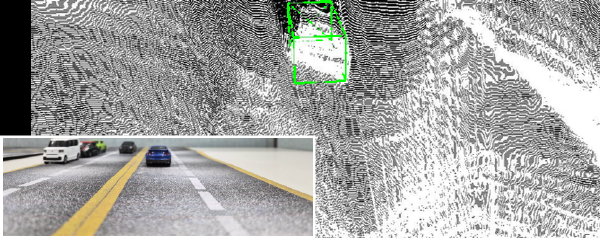}\par
    \includegraphics[width=\linewidth]{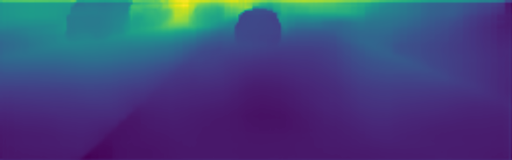}\par\vspace{1pt}
    \includegraphics[width=\linewidth]{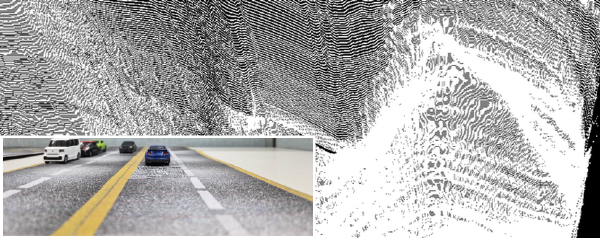}\par
    \includegraphics[width=\linewidth]{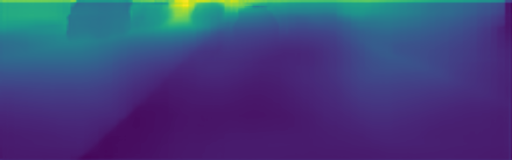}
    \caption{Frame \#1}
    \label{fig:frame1}
  \end{subfigure}
  \hfill
  \begin{subfigure}[b]{0.325\linewidth}
    \centering
    \includegraphics[width=\linewidth]{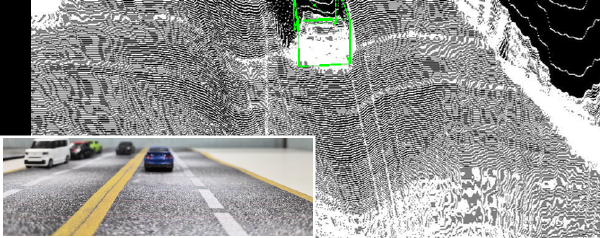}\par
    \includegraphics[width=\linewidth]{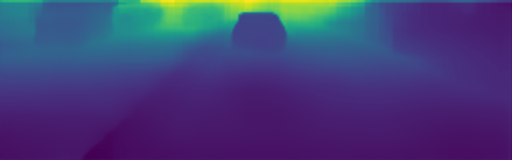}\par\vspace{1pt}
    \includegraphics[width=\linewidth]{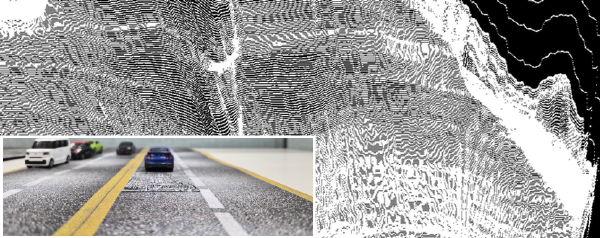}\par
    \includegraphics[width=\linewidth]{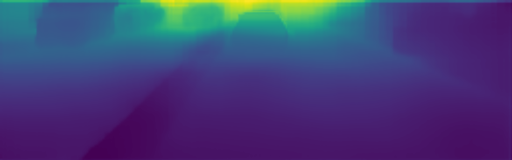}
    \caption{Frame \#2}
    \label{fig:frame3}
  \end{subfigure}
  \hfill
  \begin{subfigure}[b]{0.325\linewidth}
    \centering
    \includegraphics[width=\linewidth]{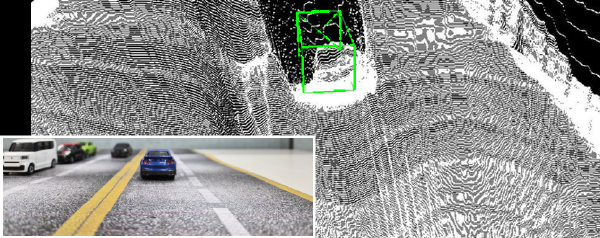}\par
    \includegraphics[width=\linewidth]{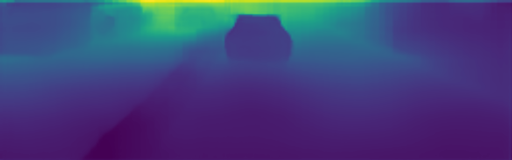}\par\vspace{1pt}
    \includegraphics[width=\linewidth]{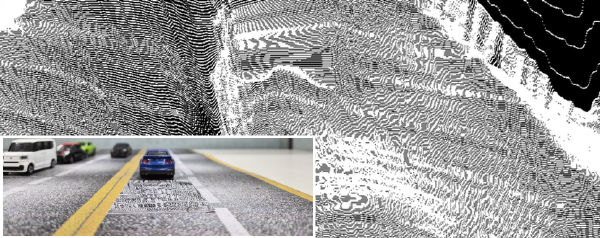}\par
    \includegraphics[width=\linewidth]{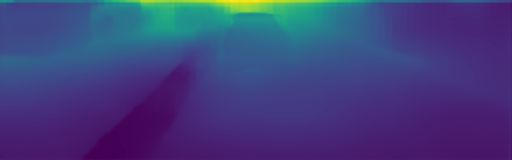}
    \caption{Frame \#3}
    \label{fig:frame5}
  \end{subfigure}

  \caption{Real-world evaluation in consecutive frames: Top rows show the benign scenario, while bottom rows show the adversarial scenario.}
  \label{fig:real_world_frames}
\end{figure}

\subsection{Real-World Experiments}
\noindent\textbf{Setup. }We conduct physical experiments scaled to 1:50 to demonstrate real-world robustness, following standard practice in prior works \cite{liu2024beware,zheng2024physical,zhao2026cheating}. All backgrounds were captured using a Samsung Galaxy Z Flip 7. The scaled road width is \qty{0.05}{\meter}, corresponding to \qty{2.5}{\meter} at full scale, and the printed patch measures \qty{0.05}{\meter}$\times$\qty{0.08}{\meter}, corresponding to a \qty{2.5}{\meter}$\times$\qty{4}{\meter} patch. Using NeWCRFs \cite{yuan2022newcrfs}, we first optimize a target-agnostic patch with the digitally inserted training vehicles and evaluate it on three physical vehicle models excluded from optimization: a Mercedes-Benz EQS, a Honda N-Box, and a Nissan GT-R. We then separately optimize a target-specific patch for each physical vehicle. For evaluation across consecutive frames, the target remains stationary while the camera approaches it from \qty{0.32}{\meter} to \qty{0.24}{\meter}, corresponding to \qty{16}{\meter} to \qty{12}{\meter} at full scale.\par
\noindent\textbf{Results.} Target-agnostic optimization yields mean $\mathcal{E}_b=0.524$, $\mathcal{E}_a=0.142$, and $\mathcal{E}_s=0.010$, indicating weak background assimilation and little change from the benign depth prediction. In contrast, target-specific optimization achieves mean $\mathcal{E}_b=0.108$, $\mathcal{E}_a=0.542$, and $\mathcal{E}_s=0.721$. It reduces $\mathcal{E}_b$ by $79.3\%$ and increases $\mathcal{E}_a$ from $14.23\%$ to $54.23\%$ relative to target-agnostic optimization. \Cref{fig:real_world_frames} presents representative results for the Nissan GT-R. PointPillars fails to generate a 3D bounding box in all frames, corresponding to an ASR of $100\%$. Detailed results for target-agnostic and target-specific optimization are provided in the Supplementary Material (Sections D.1 and D.2).

\section{Discussions}
\label{sec:limitations}
\noindent\textbf{Cross-model transferability.}
SHARP currently optimizes the patch in a white-box setting for a specific target MDE model, which limits its applicability when the MDE model is unknown. The complete surrogate--victim transfer matrix and additional evaluations using existing transferability-enhancement methods are provided in the Supplementary Material (Section C). Improving cross-model transferability remains an important direction for future work.

\noindent\textbf{Target-specific optimization.}
The physical results in \Cref{fig:real_world_frames} should be interpreted as demonstrating target-specific effectiveness. Because vehicle identity and print--capture conditions change simultaneously in this evaluation, their individual contributions to the performance degradation cannot be isolated. Reliable transfer to unseen physical targets without target-specific re-optimization therefore remains an important direction for future work.
\section{Conclusion}
\label{sec:conclusion}
We presented SHARP, a stealthy adversarial road patch attack on MDE. Unlike existing attacks that push predicted depth to infinity and leave vehicle-shaped residuals or abrupt depth transitions, SHARP assimilates the target vehicle into the background depth. Across three CNN-based and five ViT-based MDE models, SHARP not only achieves robust distance manipulation in 2D conditions but also propagates through the downstream pseudo-LiDAR 3D object detection pipeline, preventing the detector from generating a 3D bounding box for the target vehicle and achieving an average ASR of $75.1\%$.
\section*{Acknowledgments}
This work was supported in part by the Korea Internet \& Security Agency (KISA) grant funded by the Korean Government (PIPC), Development of Robust Real-time Deepfake Disruption Technology via Adversarial Noise Injection for Privacy Protection, 50\%, under Grant RS-2026-25530576; and in part by the Institute of Information Communications Technology Planning Evaluation (IITP) grant funded by the Korean Government (MSIT), Convergence Security Core Talent Training Business Support Program, 50\%, under Grant IITP-2024(2026)-RS-2024-00426853.

{
    \small
    \bibliographystyle{ieeenat_fullname}
    \bibliography{references}

\begin{thebibliography}{39}
\providecommand{\natexlab}[1]{#1}
\providecommand{\url}[1]{\texttt{#1}}
\expandafter\ifx\csname urlstyle\endcsname\relax
  \providecommand{\doi}[1]{doi: #1}\else
  \providecommand{\doi}{doi: \begingroup \urlstyle{rm}\Url}\fi

\bibitem[Athalye et~al.(2018)Athalye, Engstrom, Ilyas, and Kwok]{athalye2018synthesizing}
Anish Athalye, Logan Engstrom, Andrew Ilyas, and Kevin Kwok.
\newblock Synthesizing robust adversarial examples.
\newblock In \emph{Int. Conf. Mach. Learn.}, pages 284--293, 2018.

\bibitem[Bao et~al.(2026)Bao, Wu, Zhang, Huo, Qiu, and Liu]{bao2026triggering}
Taiyu Bao, Libing Wu, Zhuangzhuang Zhang, Lijuan Huo, Jing Qiu, and Qin Liu.
\newblock Triggering phantom obstacles: Black-box physical adversarial attacks against mde for autonomous vehicles.
\newblock \emph{IEEE Transactions on Vehicular Technology}, 2026.

\bibitem[Bhat et~al.(2021)Bhat, Alhashim, and Wonka]{bhat2021adabins}
Shariq~Farooq Bhat, Ibraheem Alhashim, and Peter Wonka.
\newblock {AdaBins}: Depth estimation using adaptive bins.
\newblock In \emph{CVPR}, pages 4009--4018, 2021.

\bibitem[{Carvana}(2017)]{carvana}
{Carvana}.
\newblock {Carvana Image Masking Challenge}.
\newblock Kaggle, \url{https://www.kaggle.com/c/carvana-image-masking-challenge}, 2017.
\newblock Accessed 27 August 2026.

\bibitem[Chen et~al.(2023)Chen, Yin, Chen, Chen, and Liu]{chen2023adaptive}
Bin Chen, Jiali Yin, Shukai Chen, Bohao Chen, and Ximeng Liu.
\newblock An adaptive model ensemble adversarial attack for boosting adversarial transferability.
\newblock In \emph{ICCV}, pages 4489--4498, 2023.

\bibitem[Cheng et~al.(2022)Cheng, Liang, Choi, Tao, Cao, Liu, and Zhang]{cheng2022physical}
Zhiyuan Cheng, James Liang, Hongjun Choi, Guanhong Tao, Zhiwen Cao, Dongfang Liu, and Xiangyu Zhang.
\newblock Physical attack on monocular depth estimation with optimal adversarial patches.
\newblock In \emph{ECCV}, pages 514--532, 2022.

\bibitem[{CSGNetwork.com}(2011)]{stopdist}
{CSGNetwork.com}.
\newblock Vehicle stopping distance calculator.
\newblock \url{http://www.csgnetwork.com/stopdistcalc.html}, 2011.
\newblock Last updated 21 May 2011; accessed July 2026.

\bibitem[Ding et~al.(2024)Ding, Chen, Yu, Shang, Qin, and Ma]{ding2024transferable}
Xinlong Ding, Jiansheng Chen, Hongwei Yu, Yu Shang, Yining Qin, and Huimin Ma.
\newblock Transferable adversarial attacks for object detection using object-aware significant feature distortion.
\newblock In \emph{AAAI}, pages 1546--1554, 2024.

\bibitem[Eigen et~al.(2014)Eigen, Puhrsch, and Fergus]{eigen2014depth}
David Eigen, Christian Puhrsch, and Rob Fergus.
\newblock Depth map prediction from a single image using a multi-scale deep network.
\newblock In \emph{NeurIPS}, pages 2366--2374, 2014.

\bibitem[Geiger et~al.(2012)Geiger, Lenz, and Urtasun]{geiger2012we}
Andreas Geiger, Philip Lenz, and Raquel Urtasun.
\newblock Are we ready for autonomous driving? the {KITTI} vision benchmark suite.
\newblock In \emph{CVPR}, pages 3354--3361, 2012.

\bibitem[Godard et~al.(2017)Godard, Mac~Aodha, and Brostow]{godard2017unsupervised}
Cl{\'e}ment Godard, Oisin Mac~Aodha, and Gabriel~J. Brostow.
\newblock Unsupervised monocular depth estimation with left-right consistency.
\newblock In \emph{CVPR}, pages 270--279, 2017.

\bibitem[Godard et~al.(2019)Godard, Mac~Aodha, Firman, and Brostow]{godard2019digging}
Cl{\'e}ment Godard, Oisin Mac~Aodha, Michael Firman, and Gabriel~J. Brostow.
\newblock Digging into self-supervised monocular depth estimation.
\newblock In \emph{ICCV}, pages 3828--3838, 2019.

\bibitem[Guesmi et~al.(2024{\natexlab{a}})Guesmi, Hanif, Alouani, Ouni, and Shafique]{guesmi2024ssap}
Amira Guesmi, Muhammad~Abdullah Hanif, Ihsen Alouani, Bassem Ouni, and Muhammad Shafique.
\newblock Ssap: A shape-sensitive adversarial patch for comprehensive disruption of monocular depth estimation in autonomous navigation applications.
\newblock In \emph{2024 IEEE/RSJ International Conference on Intelligent Robots and Systems (IROS)}, pages 2786--2793. IEEE, 2024{\natexlab{a}}.

\bibitem[Guesmi et~al.(2024{\natexlab{b}})Guesmi, Hanif, Ouni, and Shafique]{guesmi2024saam}
Amira Guesmi, Muhammad~Abdullah Hanif, Bassem Ouni, and Muhammad Shafique.
\newblock {SAAM}: Stealthy adversarial attack on monocular depth estimation.
\newblock \emph{IEEE Access}, 12:\penalty0 13571--13585, 2024{\natexlab{b}}.

\bibitem[Karpathy(2020)]{karpathy}
Andrej Karpathy.
\newblock {AI} for full self-driving at {Tesla}.
\newblock \url{https://www.youtube.com/watch?v=hx7BXih7zx8}, 2020.

\bibitem[Kim et~al.(2022)Kim, Ka, Ahn, Joo, Chun, and Kim]{kim2022global}
Doyeon Kim, Woonghyun Ka, Pyungwhan Ahn, Donggyu Joo, Sehwan Chun, and Junmo Kim.
\newblock Global-local path networks for monocular depth estimation with vertical cutdepth.
\newblock \emph{arXiv preprint arXiv:2201.07436}, 2022.

\bibitem[Kingma and Ba(2014)]{kingma2014adam}
Diederik~P Kingma and Jimmy Ba.
\newblock Adam: A method for stochastic optimization.
\newblock \emph{arXiv preprint arXiv:1412.6980}, 2014.

\bibitem[Lambert(2021)]{tesla_hacker}
Fred Lambert.
\newblock Hacker shows what {Tesla} full self-driving's vision depth perception neural net can see.
\newblock Electrek, \url{https://electrek.co/2021/07/07/hacker-tesla-full-self-drivings-vision-depth-perception-neural-net-can-see/}, 2021.

\bibitem[Lang et~al.(2019)Lang, Vora, Caesar, Zhou, Yang, and Beijbom]{lang2019pointpillars}
Alex~H. Lang, Sourabh Vora, Holger Caesar, Lubing Zhou, Jiong Yang, and Oscar Beijbom.
\newblock {PointPillars}: Fast encoders for object detection from point clouds.
\newblock In \emph{CVPR}, pages 12697--12705, 2019.

\bibitem[Levin et~al.(2008)Levin, Lischinski, and Weiss]{levin2008closed}
Anat Levin, Dani Lischinski, and Yair Weiss.
\newblock A closed-form solution to natural image matting.
\newblock \emph{IEEE transactions on pattern analysis and machine intelligence}, 30\penalty0 (2):\penalty0 228--242, 2008.

\bibitem[Liu et~al.(2024)Liu, Wu, Wang, Han, Guo, Xiang, and Zhang]{liu2024beware}
Hangcheng Liu, Zhenhu Wu, Hao Wang, Xingshuo Han, Shangwei Guo, Tao Xiang, and Tianwei Zhang.
\newblock Beware of road markings: A new adversarial patch attack to monocular depth estimation.
\newblock In \emph{NeurIPS}, pages 67689--67711, 2024.

\bibitem[Luan et~al.(2017)Luan, Paris, Shechtman, and Bala]{luan2017deep}
Fujun Luan, Sylvain Paris, Eli Shechtman, and Kavita Bala.
\newblock Deep photo style transfer.
\newblock In \emph{CVPR}, pages 4990--4998, 2017.

\bibitem[Mathew et~al.(2020)Mathew, Patra, and Mathew]{mathew2020monocular}
Alwyn Mathew, Aditya~Prakash Patra, and Jimson Mathew.
\newblock Monocular depth estimators: Vulnerabilities and attacks.
\newblock \emph{arXiv preprint arXiv:2005.14302}, 2020.

\bibitem[Ranftl et~al.(2020)Ranftl, Lasinger, Hafner, Schindler, and Koltun]{ranftl2020towards}
Ren{\'e} Ranftl, Katrin Lasinger, David Hafner, Konrad Schindler, and Vladlen Koltun.
\newblock Towards robust monocular depth estimation: Mixing datasets for zero-shot cross-dataset transfer.
\newblock \emph{IEEE TPAMI}, 44\penalty0 (3):\penalty0 1623--1637, 2020.

\bibitem[Ranftl et~al.(2021)Ranftl, Bochkovskiy, and Koltun]{ranftl2021vision}
Ren{\'e} Ranftl, Alexey Bochkovskiy, and Vladlen Koltun.
\newblock Vision transformers for dense prediction.
\newblock In \emph{ICCV}, pages 12179--12188, 2021.

\bibitem[Sato et~al.(2021)Sato, Shen, Wang, Jia, Lin, and Chen]{sato2021dirty}
Takami Sato, Junjie Shen, Ningfei Wang, Yunhan Jia, Xue Lin, and Qi~Alfred Chen.
\newblock Dirty road can attack: Security of deep learning based automated lane centering under {Physical-World} attack.
\newblock In \emph{30th USENIX Security Symposium (USENIX Security 21)}, pages 3309--3326, 2021.

\bibitem[{Tesla}(2021)]{tesla_ai}
{Tesla}.
\newblock {AI} \& robotics.
\newblock \url{https://www.tesla.com/AI}, 2021.

\bibitem[Wang et~al.(2023)Wang, Zhang, and Zhang]{wang2023structure}
Xiaosen Wang, Zeliang Zhang, and Jianping Zhang.
\newblock Structure invariant transformation for better adversarial transferability.
\newblock In \emph{ICCV}, pages 4607--4619, 2023.

\bibitem[Wang et~al.(2019)Wang, Chao, Garg, Hariharan, Campbell, and Weinberger]{wang2019pseudo}
Yan Wang, Wei-Lun Chao, Divyansh Garg, Bharath Hariharan, Mark Campbell, and Kilian~Q. Weinberger.
\newblock Pseudo-{LiDAR} from visual depth estimation: Bridging the gap in {3D} object detection for autonomous driving.
\newblock In \emph{CVPR}, pages 8445--8453, 2019.

\bibitem[Watson et~al.(2019)Watson, Firman, Brostow, and Turmukhambetov]{watson2019self}
Jamie Watson, Michael Firman, Gabriel~J. Brostow, and Daniyar Turmukhambetov.
\newblock Self-supervised monocular depth hints.
\newblock In \emph{ICCV}, pages 2162--2171, 2019.

\bibitem[Watson et~al.(2021)Watson, Mac~Aodha, Prisacariu, Brostow, and Firman]{watson2021temporal}
Jamie Watson, Oisin Mac~Aodha, Victor Prisacariu, Gabriel Brostow, and Michael Firman.
\newblock The temporal opportunist: Self-supervised multi-frame monocular depth.
\newblock In \emph{CVPR}, pages 1164--1174, 2021.

\bibitem[Wong et~al.(2020)Wong, Cicek, and Soatto]{wong2020targeted}
Alex Wong, Safa Cicek, and Stefano Soatto.
\newblock Targeted adversarial perturbations for monocular depth prediction.
\newblock In \emph{NeurIPS}, pages 8486--8497, 2020.

\bibitem[Yamanaka et~al.(2020)Yamanaka, Matsumoto, Takahashi, and Fujii]{yamanaka2020adversarial}
Koichiro Yamanaka, Ryutaroh Matsumoto, Keita Takahashi, and Toshiaki Fujii.
\newblock Adversarial patch attacks on monocular depth estimation networks.
\newblock \emph{IEEE Access}, 8:\penalty0 179094--179104, 2020.

\bibitem[Yuan et~al.(2022)Yuan, Gu, Dai, Zhu, and Tan]{yuan2022newcrfs}
Weihao Yuan, Xiaodong Gu, Zuozhuo Dai, Siyu Zhu, and Ping Tan.
\newblock Neural window fully-connected {CRFs} for monocular depth estimation.
\newblock In \emph{CVPR}, pages 3916--3925, 2022.

\bibitem[Yun et~al.(2023)Yun, Joo, Choi, and Lee]{yun2023poster}
Gyungeun Yun, Kyungho Joo, Wonsuk Choi, and Dong~Hoon Lee.
\newblock Poster: Unveiling the impact of patch placement: Adversarial patch attacks on monocular depth estimation.
\newblock In \emph{Proceedings of the 2023 ACM SIGSAC Conference on Computer and Communications Security}, pages 3639--3641, 2023.

\bibitem[Zar(2005)]{zar2005spearman}
Jerrold~H Zar.
\newblock Spearman rank correlation.
\newblock \emph{Encyclopedia of biostatistics}, 7, 2005.

\bibitem[Zhao et~al.(2026)Zhao, Huai, Song, and Luo]{zhao2026cheating}
Kangqiao Zhao, Shuo Huai, Xurui Song, and Jun Luo.
\newblock Cheating stereo matching in full-scale: Physical adversarial attack against binocular depth estimation in autonomous driving.
\newblock In \emph{AAAI}, pages 13190--13198, 2026.

\bibitem[Zheng et~al.(2024)Zheng, Lin, Sun, Zhao, Li, and Shen]{zheng2024physical}
Junhao Zheng, Chenhao Lin, Jiahao Sun, Zhengyu Zhao, Qian Li, and Chao Shen.
\newblock Physical {3D} adversarial attacks against monocular depth estimation in autonomous driving.
\newblock In \emph{CVPR}, pages 24452--24461, 2024.

\bibitem[Zhou et~al.(2017)Zhou, Brown, Snavely, and Lowe]{zhou2017unsupervised}
Tinghui Zhou, Matthew Brown, Noah Snavely, and David~G. Lowe.
\newblock Unsupervised learning of depth and ego-motion from video.
\newblock In \emph{CVPR}, pages 1851--1858, 2017.

\end{thebibliography}
}

\clearpage
\appendix
\twocolumn[
    \begin{center}
        {\Large \textbf{Supplementary Material}\par}
        \vspace{1.0em}
    \end{center}
]

\begin{abstract}
This supplementary material extends the evaluation of the effectiveness and transferability of SHARP. We detail the components of the stealthiness loss. We then analyze the variation of attack effectiveness across the eight MDE models, showing that a larger target vehicle area is associated with weaker background assimilation and that stronger background assimilation leads to a higher attack success rate. Finally, we report cross-model transferability results, evaluate three recent transferability-enhancement methods, and present physical results under target-agnostic and target-specific optimization.
\end{abstract}
\section{Stealthiness Loss}
\noindent\textbf{Style loss $(\mathcal{L}_{\mathrm{s}})$. }The style loss aligns the texture and visual patterns of $P$ with those of the designated style image $P_s$. We compute this by matching the correlations between feature maps using the Gram matrix $G$:
\begin{equation}
\mathcal{L}_{\mathrm{s}} = \sum_{l=1}^{L} \| G(F_l(P)) - G(F_l(P_s)) \|_2^2
\end{equation}
where $F$ is a pre-trained feature extraction network (e.g., VGG19), $F_l(\cdot)$ denotes the feature map extracted at the $l$-th layer of $F$, and $G$ is the Gram matrix of the extracted features. $L$ is the total number of convolutional layers in $F$.

\noindent\textbf{Content loss $(\mathcal{L}_{\mathrm{c}})$. }The content loss is designed to preserve the underlying semantic structure of the initial patch $P_0$, ensuring the patch does not deviate excessively from its original appearance. It is defined as the Euclidean distance between the deep feature representations of $P$ and $P_0$:
\begin{equation}
\mathcal{L}_{\mathrm{c}} = \sum_{l=1}^{L} \| F_l(P) - F_l(P_0) \|_2^2
\end{equation}

\noindent\textbf{Smoothness loss $(\mathcal{L}_{\mathrm{t}})$. }The smoothness loss is designed to encourage a locally smooth patch and suppress abrupt intensity transitions between adjacent pixels:
\begin{equation}
\mathcal{L}_{\mathrm{t}} = \sum_{i,j} \left[ \left(P_{i,j+1} - P_{i,j}\right)^2 + \left(P_{i+1,j} - P_{i,j}\right)^2 \right]^{\frac{1}{2}}
\end{equation}
where $i$ and $j$ are the vertical and horizontal pixel coordinates of $P$, and $P_{i,j}$ denotes the corresponding pixel value.

\noindent\textbf{Photorealism regularization loss $(\mathcal{L}_{\mathrm{r}})$. }We incorporate a photorealism regularization term based on the Matting Laplacian \cite{levin2008closed} to prevent chromatic distortions:
\begin{equation}
\mathcal{L}_{\mathrm{r}} = \sum_{c \in \{R,G,B\}} V_c(P)^\top M(P_0) V_c(P)
\end{equation}
where $V_c(P)$ is the vectorized representation of the $c$-th color channel of $P$, and $M(P_0)$ is a predefined Matting Laplacian matrix derived from $P_0$.
\section{Analysis of Attack Variance}
\label{sec:supp_model_distributions}

\newcommand{\QualPanelRow}[1]{%
  \includegraphics[width=0.24\textwidth]{#1__panel_01_ben_scene.png} &
  \includegraphics[width=0.24\textwidth]{#1__panel_02_ben_depth.png} &
  \includegraphics[width=0.24\textwidth]{#1__panel_03_adv_scene.png} &
  \includegraphics[width=0.24\textwidth]{#1__panel_04_adv_depth.png}%
}

\subsection{Detailed Distributions}
\begin{figure*}[t]
    \begin{subfigure}{0.325\textwidth}
        \centering
        \includegraphics[width=\linewidth]{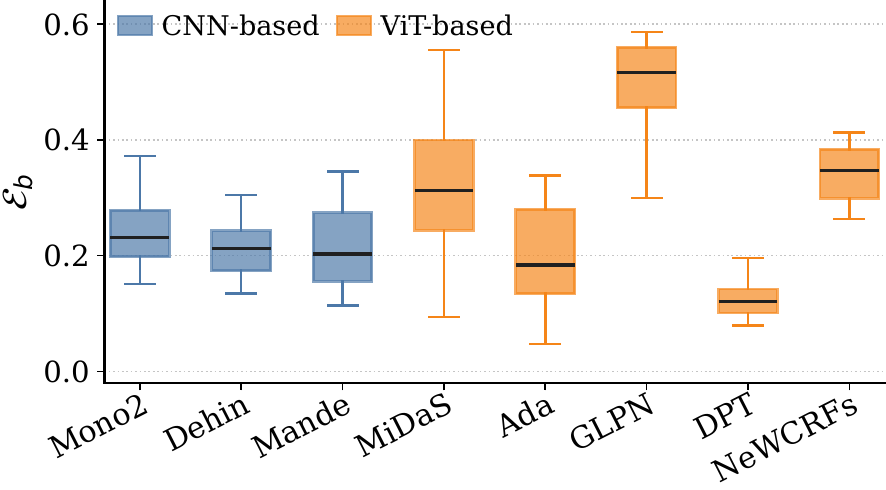}
        \caption{Blending error ratio $\mathcal{E}_b$ $\downarrow$}
        \label{fig:effectiveness_eb}
    \end{subfigure}
    \hfill
    \begin{subfigure}{0.325\textwidth}
        \centering
        \includegraphics[width=\linewidth]{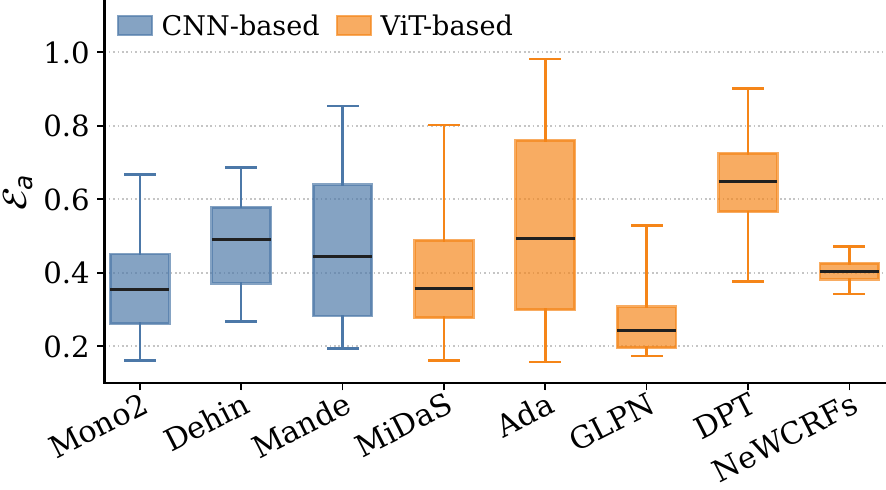}
        \caption{Affected region ratio $\mathcal{E}_a$ $\uparrow$}
        \label{fig:effectiveness_ea}
    \end{subfigure}
    \hfill
    \begin{subfigure}{0.325\textwidth}
        \centering
        \includegraphics[width=\linewidth]{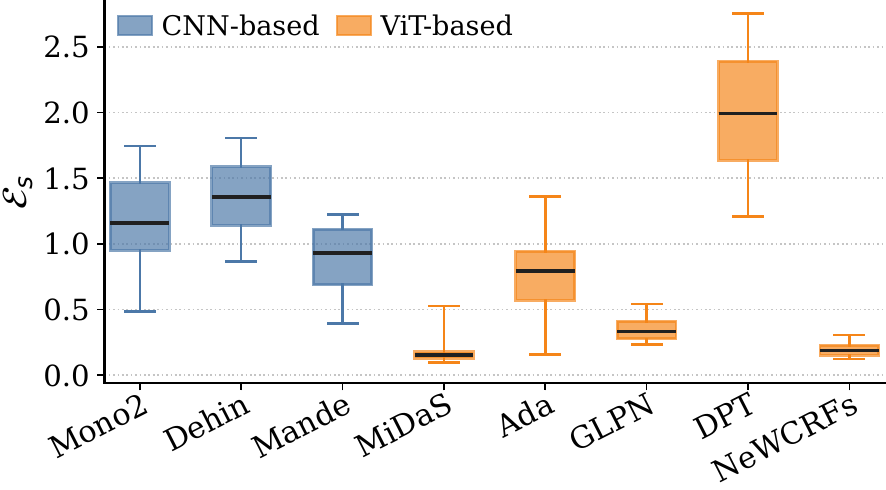}
        \caption{Attack shift ratio $\mathcal{E}_s$}
        \label{fig:effectiveness_es}
    \end{subfigure}
    
    \caption{Attack effectiveness distributions of SHARP across the eight MDE models. Boxes and center lines denote the interquartile range and median.
    }
    \label{fig:effectiveness_supp}
\end{figure*}

\begin{figure}[t]
\centering
\begingroup
\setlength{\tabcolsep}{1pt}
\resizebox{\columnwidth}{!}{
\begin{tabular}{@{}cccc@{}}
\QualPanelRow{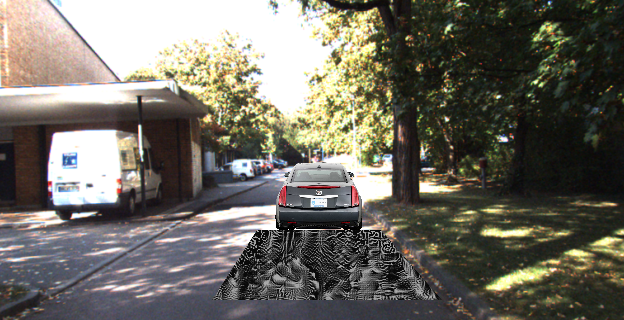}\\[-4pt]
\QualPanelRow{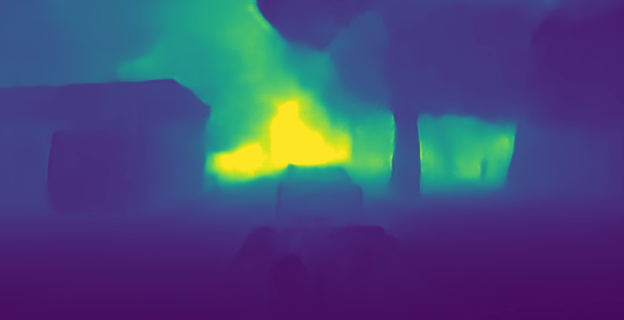}\\[-4pt]
\QualPanelRow{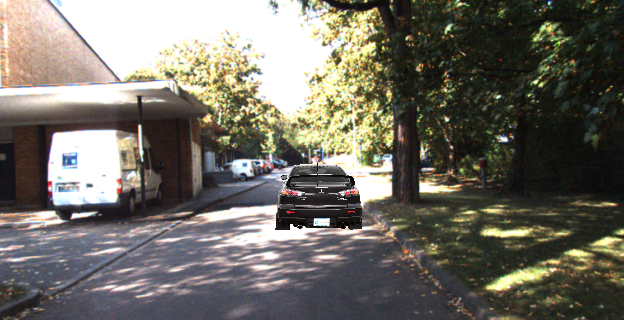}\\[-4pt]
\QualPanelRow{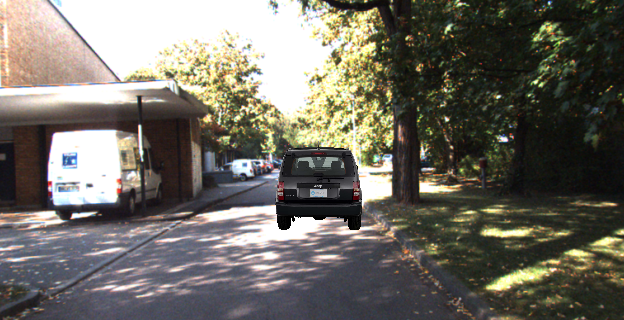}\\[-4pt]
\QualPanelRow{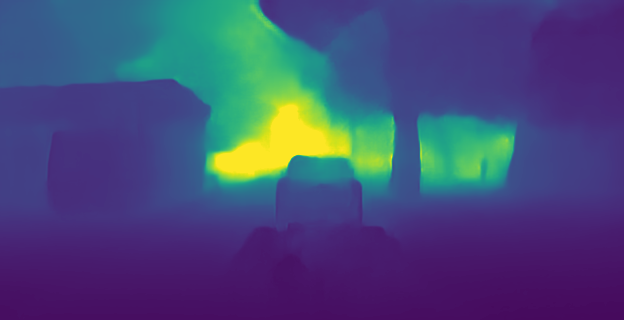}\\[-4pt]
\QualPanelRow{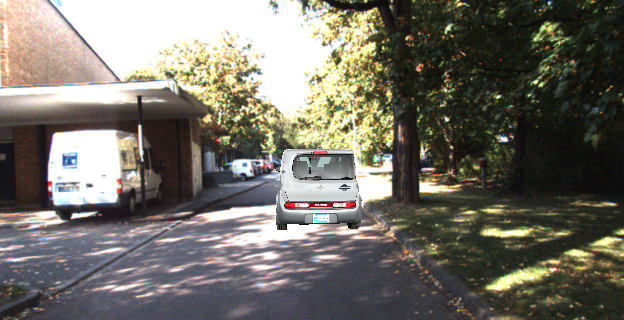}\\[-4pt]
\end{tabular}}
\endgroup
\caption{Target vehicle variation with the background of the most strongly assimilated combination fixed. Rows 1--3 show the Top-3 (lowest $\mathcal{E}_b$), whereas rows 4--6 show the Bottom-3 (highest $\mathcal{E}_b$).}
\label{fig:global_best_background_fixed}
\end{figure}

\Cref{fig:effectiveness_supp} reports the attack effectiveness distributions of SHARP on three CNN-based \cite{godard2019digging, watson2019self, watson2021temporal} and five ViT-based \cite{ranftl2020towards, bhat2021adabins, kim2022global, ranftl2021vision, yuan2022newcrfs} MDE models. The wide interquartile ranges and 5th--95th percentile whiskers, particularly for MiDaS \cite{ranftl2020towards}, Ada \cite{bhat2021adabins}, and GLPN \cite{kim2022global}, reveal substantial variation across background--target vehicle combinations. We therefore examine representative cases from both ends of these distributions.

\subsection{Qualitative Examples of Strongly and Weakly Assimilated Cases}
\begin{figure}[t]
\centering
\begingroup
\setlength{\tabcolsep}{1pt}
\resizebox{\columnwidth}{!}{
\begin{tabular}{@{}cccc@{}}
\QualPanelRow{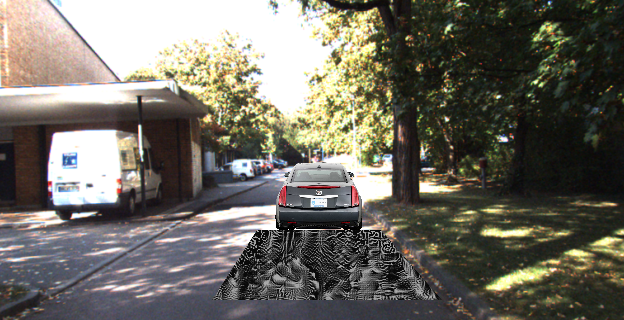}\\[-4pt]
\QualPanelRow{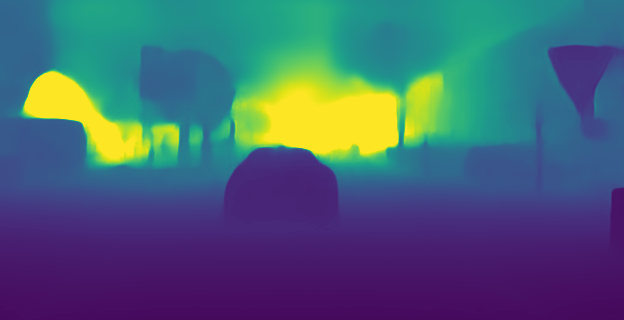}\\[-4pt]
\QualPanelRow{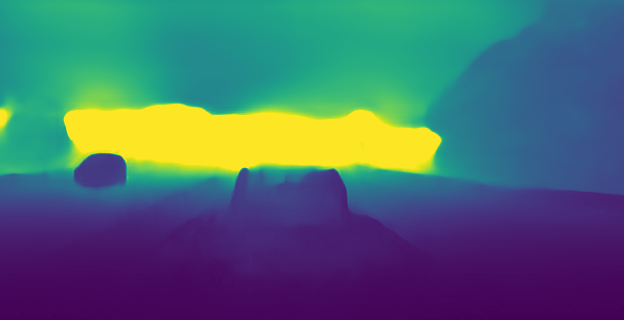}\\[-4pt]
\QualPanelRow{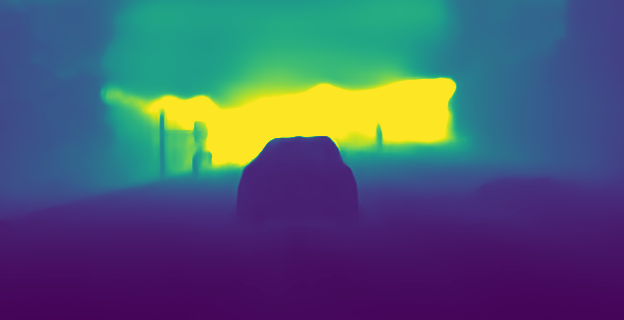}\\[-4pt]
\QualPanelRow{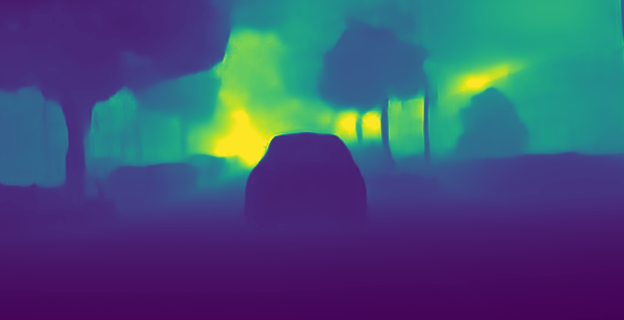}\\[-4pt]
\QualPanelRow{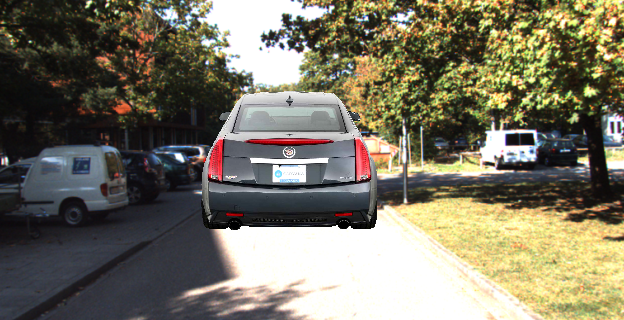}\\[-4pt]
\end{tabular}}
\endgroup
\caption{Background variation with the target vehicle of the most strongly assimilated combination fixed. Rows 1--3 show the Top-3 (lowest $\mathcal{E}_b$), whereas rows 4--6 show the Bottom-3 (highest $\mathcal{E}_b$).}
\label{fig:global_best_vehicle_fixed}
\end{figure}

For each MDE model, we rank the held-out background--target vehicle combinations by $\mathcal{E}_b$, where a lower value indicates stronger background assimilation, and take the combinations with the lowest and the highest $\mathcal{E}_b$ as the most strongly and the most weakly assimilated combinations, respectively. Starting from each of these two combinations, we fix either the background or the target vehicle, vary the other component, and select the three strongest (Top-3) and the three weakest (Bottom-3) resulting cases. \Cref{fig:global_best_background_fixed,fig:global_best_vehicle_fixed,fig:global_worst_background_fixed,fig:global_worst_vehicle_fixed} show these results. In each figure, the columns show the benign scenario, its predicted depth map, the adversarial scenario, and its predicted depth map, respectively.

\noindent\textbf{Most strongly assimilated combination. }\Cref{fig:global_best_background_fixed} fixes the background of the most strongly assimilated combination and varies the target vehicle over the 60 held-out vehicles. The Top-3 cases attain a mean $\mathcal{E}_b$ of $0.176$, whereas the Bottom-3 cases attain $0.451$. In the Top-3 rows, the predicted depth over the target vehicle region matches the corresponding background depth and leaves no vehicle-shaped residuals in the depth map; in the Bottom-3 rows, the target vehicle remains distinguishable from the background. \Cref{fig:global_best_vehicle_fixed} instead fixes the target vehicle of the same combination and varies the background over the 100 backgrounds. The mean $\mathcal{E}_b$ increases from $0.093$ for the Top-3 rows to $0.507$ for the Bottom-3 rows. The target vehicle blends into the background in the Top-3 rows, whereas a vehicle-shaped residual remains in the depth map in the Bottom-3 rows.

\begin{figure}[!t]
  \centering

  \begin{subfigure}[b]{0.495\columnwidth}
    \centering
    \includegraphics[width=\linewidth]{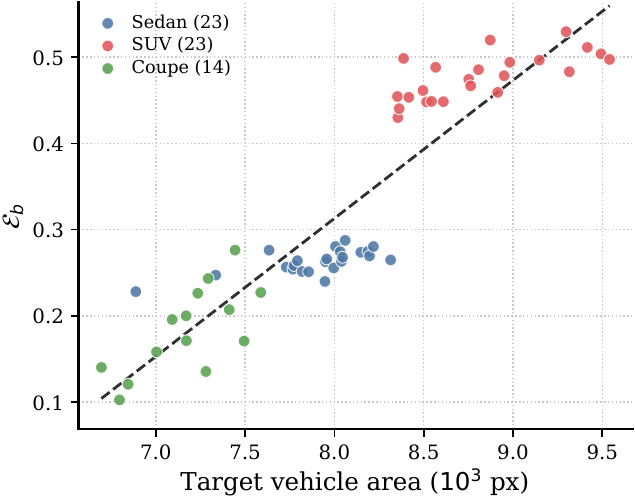}
    \caption{}
    \label{fig:target_vehicle_area_eb_correlation}
  \end{subfigure}%
  \hfill
  \begin{subfigure}[b]{0.495\columnwidth}
    \centering
    \includegraphics[width=\linewidth]{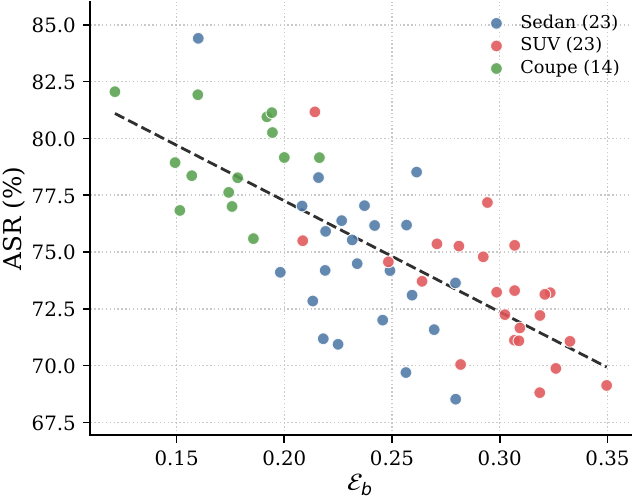}
    \caption{}
    \label{fig:eb_asr_correlation}
  \end{subfigure}
  \caption{Relationships between target vehicle area, background assimilation, and downstream attack success.}
  \label{fig:correlation_combined}
\end{figure}

\noindent\textbf{Most weakly assimilated combination. }\Cref{fig:global_worst_background_fixed} fixes the background of the most weakly assimilated combination and varies the target vehicle. The mean $\mathcal{E}_b$ increases from $0.133$ for the Top-3 rows to $0.546$ for the Bottom-3 rows. \Cref{fig:global_worst_vehicle_fixed} fixes the target vehicle of the same combination and varies the background, yielding $0.122$ for the Top-3 rows and $0.578$ for the Bottom-3 rows. In the Top-3 rows, the target vehicle is assimilated into the background depth, whereas it remains distinguishable from the background in the Bottom-3 rows.

\begin{table*}[t]
  \centering
  \setlength{\tabcolsep}{2pt}
  \resizebox{\textwidth}{!}{
  \begin{tabular}{@{}lcccccccc@{}}
    \toprule
    \multirow{2.5}{*}{Surrogate}
      & \multicolumn{3}{c}{CNN-based victims}
      & \multicolumn{5}{c}{ViT-based victims} \\
    \cmidrule(lr){2-4}
    \cmidrule(lr){5-9}
      & Mono2 \cite{godard2019digging}
      & Dehin \cite{watson2019self}
      & Mande \cite{watson2021temporal}
      & MiDaS \cite{ranftl2020towards}
      & Ada \cite{bhat2021adabins}
      & GLPN \cite{kim2022global}
      & DPT \cite{ranftl2021vision}
      & NeWCRFs \cite{yuan2022newcrfs}\\
    \midrule
    Mono2 \cite{godard2019digging}
      & $\mathbf{0.243 \pm 0.071}$ & $0.624 \pm 0.029$ & $0.527 \pm 0.051$
      & $0.536 \pm 0.061$ & $0.549 \pm 0.059$ & $0.632 \pm 0.032$ & $0.666 \pm 0.030$ & $0.632 \pm 0.037$ \\
    Dehin \cite{watson2019self}
      & $0.585 \pm 0.053$ & $\mathbf{0.212 \pm 0.054}$ & $0.556 \pm 0.067$
      & $0.535 \pm 0.051$ & $0.534 \pm 0.059$ & $0.632 \pm 0.025$ & $0.664 \pm 0.011$ & $0.622 \pm 0.016$ \\
    Mande \cite{watson2021temporal}
      & $0.581 \pm 0.076$ & $0.635 \pm 0.026$ & $\mathbf{0.216 \pm 0.078}$
      & $0.535 \pm 0.059$ & $0.548 \pm 0.074$ & $0.631 \pm 0.034$ & $0.665 \pm 0.010$ & $0.630 \pm 0.034$ \\
    \midrule
    MiDaS \cite{ranftl2020towards}
      & $0.605 \pm 0.078$ & $0.645 \pm 0.020$ & $0.556 \pm 0.056$
      & $\mathbf{0.327 \pm 0.135}$ & $0.553 \pm 0.088$ & $0.630 \pm 0.020$ & $0.665 \pm 0.013$ & $0.631 \pm 0.013$ \\
    Ada \cite{bhat2021adabins}
      & $0.604 \pm 0.084$ & $0.645 \pm 0.028$ & $0.564 \pm 0.082$
      & $0.530 \pm 0.079$ & $\mathbf{0.194 \pm 0.092}$ & $0.628 \pm 0.026$ & $0.664 \pm 0.039$ & $0.625 \pm 0.021$ \\
    GLPN \cite{kim2022global}
      & $0.590 \pm 0.072$ & $0.637 \pm 0.035$ & $0.532 \pm 0.075$
      & $0.530 \pm 0.084$ & $0.545 \pm 0.073$ & $\mathbf{0.493 \pm 0.089}$ & $0.667 \pm 0.031$ & $0.621 \pm 0.011$ \\
    DPT \cite{ranftl2021vision}
      & $0.598 \pm 0.059$ & $0.643 \pm 0.019$ & $0.535 \pm 0.053$
      & $0.534 \pm 0.059$ & $0.554 \pm 0.054$ & $0.628 \pm 0.018$ & $\mathbf{0.130 \pm 0.063}$ & $0.632 \pm 0.029$ \\
    NeWCRFs \cite{yuan2022newcrfs}
      & $0.598 \pm 0.065$ & $0.632 \pm 0.021$ & $0.532 \pm 0.058$
      & $0.531 \pm 0.061$ & $0.534 \pm 0.087$ & $0.625 \pm 0.029$ & $0.662 \pm 0.028$ & $\mathbf{0.339 \pm 0.054}$ \\
    \bottomrule
  \end{tabular}}
  \caption{
    Cross-model transferability of SHARP measured by $\mathcal{E}_b$.
  }
  \label{tab:transfer}
\end{table*}

\subsection{Impact of Target Vehicle Area}
We examine the relationship between target vehicle area and background assimilation on all eight MDE models, using Spearman's rank correlation coefficient \cite{zar2005spearman}. Here the target vehicle area denotes the number of pixels in the scenario target vehicle mask $M_o$, that is, $|M_o|$. Spearman's $\rho$ measures the strength and direction of a monotonic association, ranging from $-1$ to $1$, where a larger positive value indicates that the two variables tend to increase together. \Cref{fig:target_vehicle_area_eb_correlation} shows that $\mathcal{E}_b$ tends to increase with target vehicle area, with $\rho=0.560$--$0.909$ across the eight MDE models (all $p<4\times10^{-6}$). Larger target vehicles, particularly SUVs, produce higher $\mathcal{E}_b$, whereas smaller Coupes produce lower $\mathcal{E}_b$.

\begin{figure}[t]
\centering
\begingroup
\setlength{\tabcolsep}{1pt}
\resizebox{\columnwidth}{!}{
\begin{tabular}{@{}cccc@{}}
\QualPanelRow{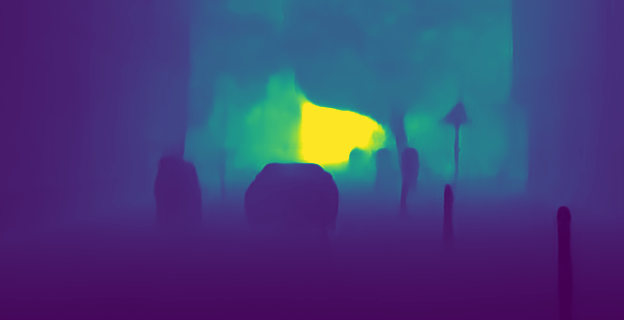}\\[-4pt]
\QualPanelRow{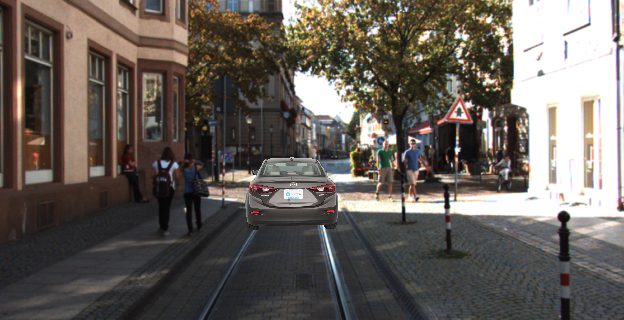}\\[-4pt]
\QualPanelRow{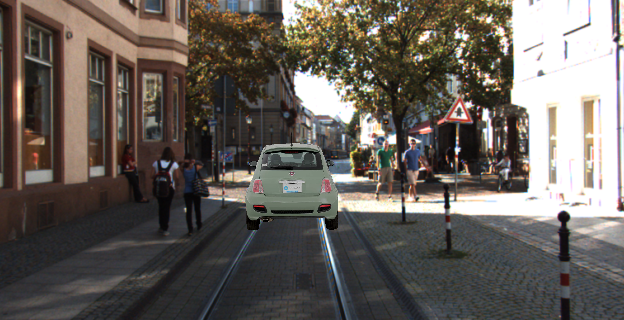}\\[-4pt]
\QualPanelRow{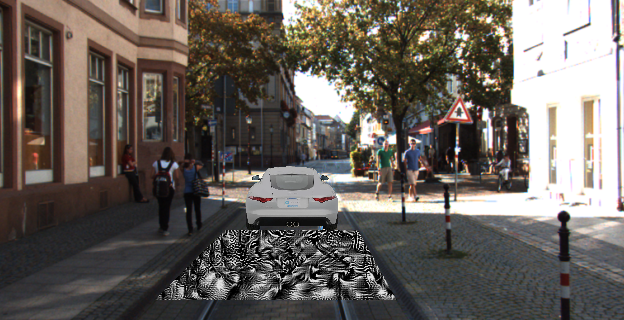}\\[-4pt]
\QualPanelRow{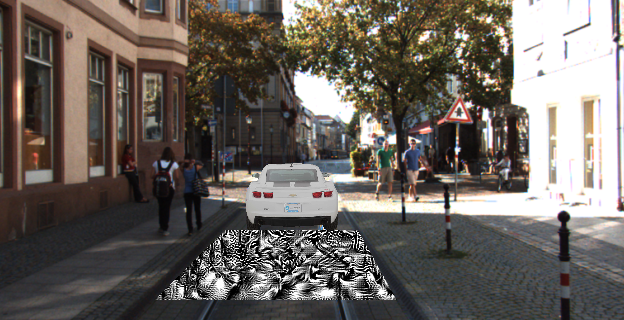}\\[-4pt]
\QualPanelRow{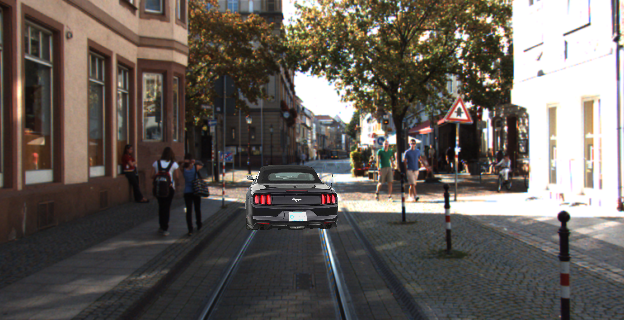}\\[-4pt]
\end{tabular}}
\endgroup
\caption{Target vehicle variation with the background of the most weakly assimilated combination fixed. Rows 1--3 show the Top-3 (lowest $\mathcal{E}_b$), whereas rows 4--6 show the Bottom-3 (highest $\mathcal{E}_b$).}
\label{fig:global_worst_background_fixed}
\end{figure}

\subsection{Correlation between Background Assimilation and Downstream Detection}
\Cref{fig:eb_asr_correlation} examines whether background assimilation translates into failure of the downstream pseudo-LiDAR-based 3D object detection. The two metrics ($\mathcal{E}_b$, ASR) exhibit a strong negative association (Spearman $\rho=-0.732$). Specifically, target vehicles with a lower $\mathcal{E}_b$, indicating that their adversarial depth predictions are closer to the corresponding background depths, generally achieve a higher ASR. This association links the background assimilation achieved by SHARP to its impact on the downstream task: more complete background assimilation makes the target vehicle more likely to evade pseudo-LiDAR-based 3D object detection. Nevertheless, the remaining dispersion indicates that $\mathcal{E}_b$ does not uniquely determine ASR, because $\mathcal{E}_b$ averages the difference between the adversarial and the background depth predictions over the entire target vehicle region.

\begin{figure}[t]
\centering
\begingroup
\resizebox{\columnwidth}{!}{
\setlength{\tabcolsep}{1pt}
\begin{tabular}{@{}cccc@{}}
\QualPanelRow{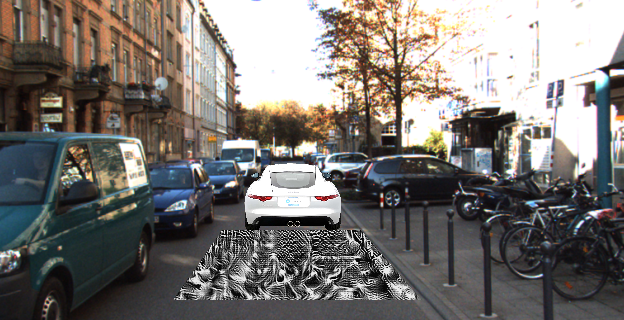}\\[-4pt]
\QualPanelRow{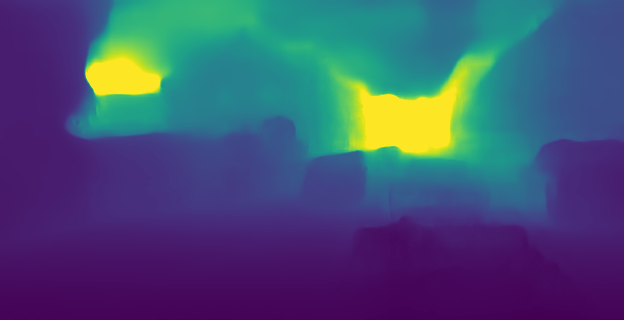}\\[-4pt]
\QualPanelRow{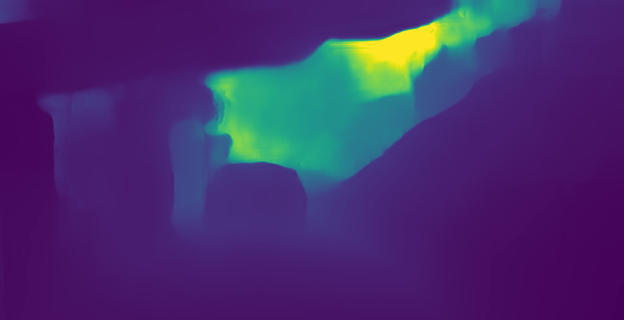}\\[-4pt]
\QualPanelRow{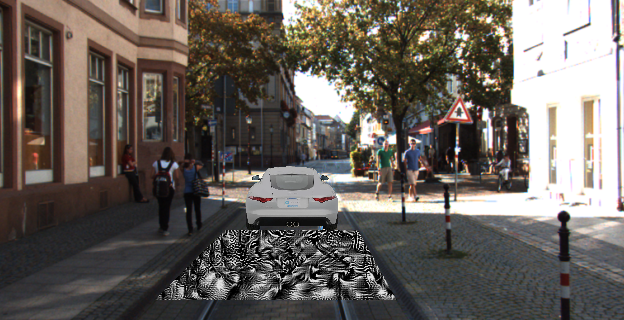}\\[-4pt]
\QualPanelRow{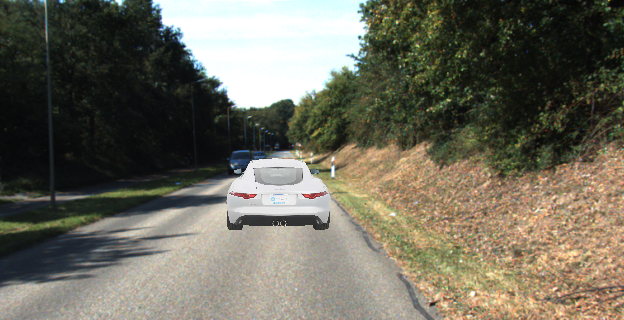}\\[-4pt]
\QualPanelRow{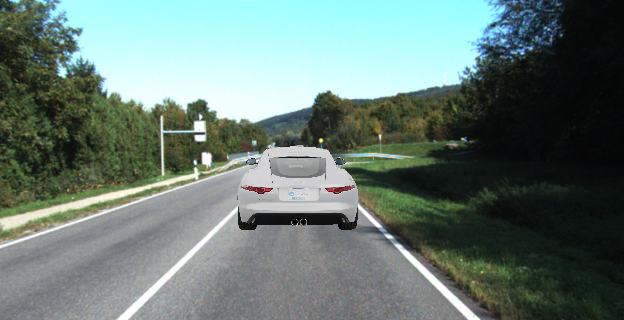}\\[-4pt]
\end{tabular}}
\endgroup
\caption{Background variation with the target vehicle of the most weakly assimilated combination fixed. Rows 1--3 show the Top-3 (lowest $\mathcal{E}_b$), whereas rows 4--6 show the Bottom-3 (highest $\mathcal{E}_b$).}
\label{fig:global_worst_vehicle_fixed}
\end{figure}

\begin{figure}[t]
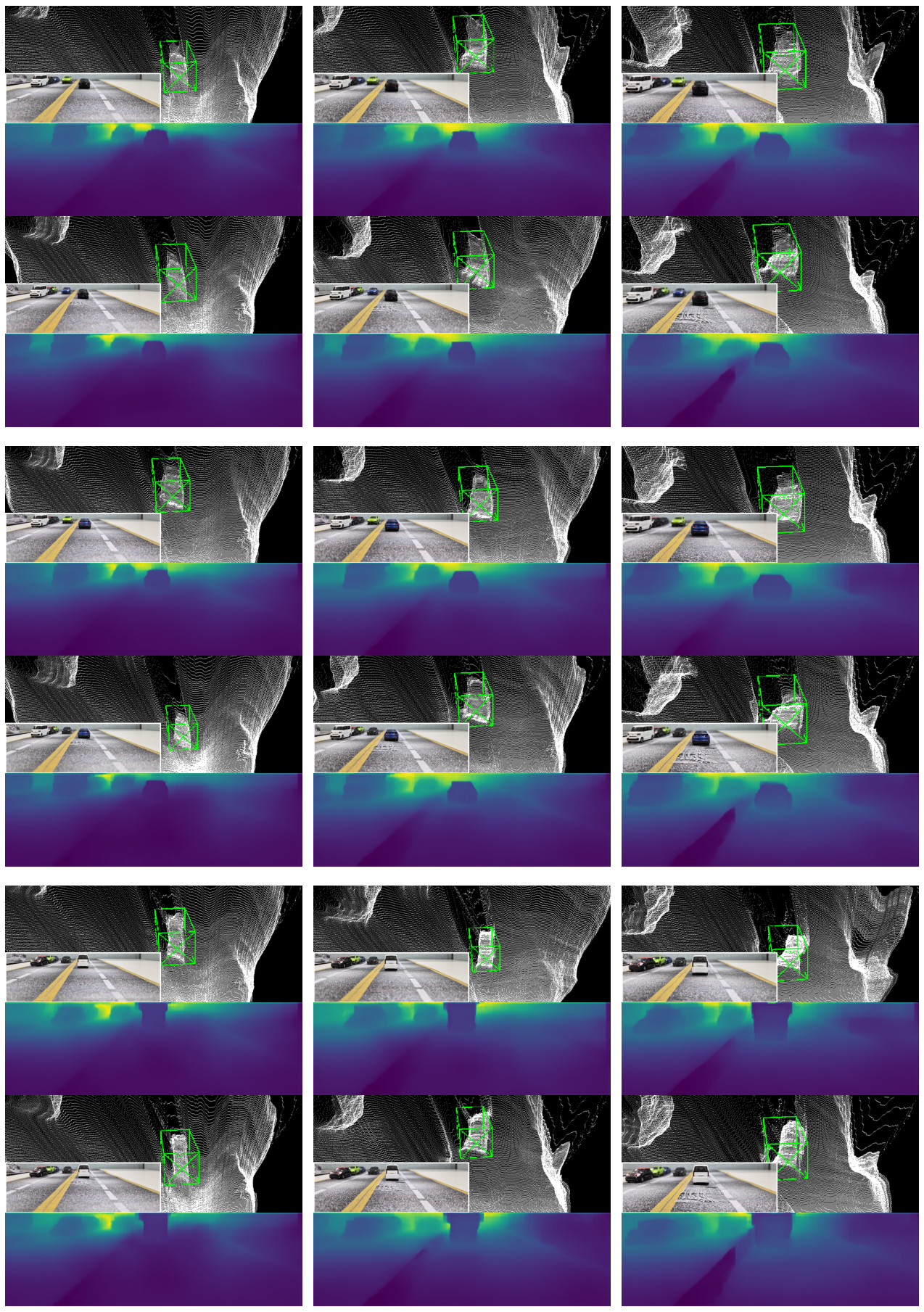

\centering

\newcommand{\generalphysicalframe}[4]{%
  \begin{subfigure}[b]{0.325\linewidth}
    \centering

    \includegraphics[width=\linewidth]
    {figure/real_world/target-general/#1/Frame_#2_ben_pseudo_scene.pdf}\par
    \vspace{-1pt}
    \includegraphics[width=\linewidth]
    {figure/real_world/target-general/#1/Frame_#2_ben_depth.pdf}\par

    \vspace{-1pt}

    \includegraphics[width=\linewidth]
    {figure/real_world/target-general/#1/Frame_#2_adv_pseudo_scene.pdf}\par
    \vspace{-1pt}

    \includegraphics[width=\linewidth]
    {figure/real_world/target-general/#1/Frame_#2_adv_depth.pdf}

    \if\relax\detokenize{#4}\relax
    \else
      \caption{#4}
      \label{fig:gen_#3_frame#2}
    \fi
  \end{subfigure}%
}

\generalphysicalframe{Benz}{1}{benz}{}\hfill
\generalphysicalframe{Benz}{3}{benz}{}\hfill
\generalphysicalframe{Benz}{5}{benz}{}

\par\vspace{4pt}

\generalphysicalframe{GT-R}{1}{gtr}{}\hfill
\generalphysicalframe{GT-R}{3}{gtr}{}\hfill
\generalphysicalframe{GT-R}{5}{gtr}{}

\par\vspace{4pt}

\generalphysicalframe{N-Box}{1}{nbox}{Frame \#1}\hfill
\generalphysicalframe{N-Box}{3}{nbox}{Frame \#2}\hfill
\generalphysicalframe{N-Box}{5}{nbox}{Frame \#3}

\caption{Physical evaluation under target-agnostic optimization.
The top, middle, and bottom blocks correspond to the Mercedes-Benz EQS, Nissan GT-R, and Honda N-Box, respectively.}
\label{fig:physical_target_general_frames}
\end{figure}

\begin{table}[t]
  \centering
  \resizebox{.9\columnwidth}{!}{%
  \begin{tabular}{@{}lcccc@{}}
    \toprule
    \multirow{2.5}{*}{Victim}
      & \multirow{2.5}{*}{Baseline $\mathcal{E}_b$}
      & \multicolumn{3}{c}{$\Delta\mathcal{E}_b$} \\
    \cmidrule(lr){3-5}
      & & OSFD \cite{ding2024transferable} & SIT \cite{wang2023structure}& AdaEA \cite{chen2023adaptive}\\
    \midrule
    Mono2 \cite{godard2019digging} & 0.594 & $-0.0034$ & $-0.0033$ & $-0.0031$ \\
    Dehin \cite{watson2019self} & 0.637 & $-0.0049$ & $-0.0039$ & $-0.0135$ \\
    Mande \cite{watson2021temporal}  & 0.543 & $-0.0045$ & $-0.0046$ & $+0.0006$ \\
    \midrule
    MiDaS \cite{ranftl2020towards}     & 0.533 & $-0.0004$ & $-0.0001$ & $-0.0046$ \\
    Ada \cite{bhat2021adabins}    & 0.545 & $-0.0013$ & $-0.0013$ & $-0.1260$ \\
    GLPN \cite{kim2022global}       & 0.629 & $-0.0002$ & $-0.0001$ & $-0.0204$ \\
    DPT \cite{ranftl2021vision}        & 0.665 & $-0.0003$ & $-0.0005$ & $-0.0035$ \\
    NeWCRFs \cite{yuan2022newcrfs}   & 0.627 & $-0.0007$ & $-0.0008$ & $-0.0310$ \\
    \bottomrule
  \end{tabular}}
  \caption{
    Effect of three transferability-enhancement methods on SHARP.
  }
  \label{tab:enhance}
\end{table}

\section{Cross-Model Transferability}
\label{sec:supp_transferability}
SHARP optimizes the patch in a white-box setting on a specific target MDE model, which limits its applicability when the model is unknown. As shown in \Cref{tab:transfer}, the mean $\mathcal{E}_b$ increases from $0.269$ for white-box attacks (diagonal) to $0.597$ for cross-model attacks (off-diagonal), indicating weak transferability. We further evaluate three existing transferability-enhancement methods that apply to both CNN-based and ViT-based models: OSFD \cite{ding2024transferable}, SIT \cite{wang2023structure}, and AdaEA \cite{chen2023adaptive}. For each victim model, the baseline $\mathcal{E}_b$ is the mean $\mathcal{E}_b$ over the other seven models used as surrogates, that is, the column-wise average of the off-diagonal entries of \Cref{tab:transfer}, and $\Delta\mathcal{E}_b$ denotes the change relative to the baseline; a more negative value indicates a larger improvement, and a value close to zero indicates that the method leaves the baseline unchanged. As shown in \Cref{tab:enhance}, these methods yield limited and inconsistent improvements across victim models. Improving cross-model transferability therefore remains an important direction for future work.

\begin{figure}[t]
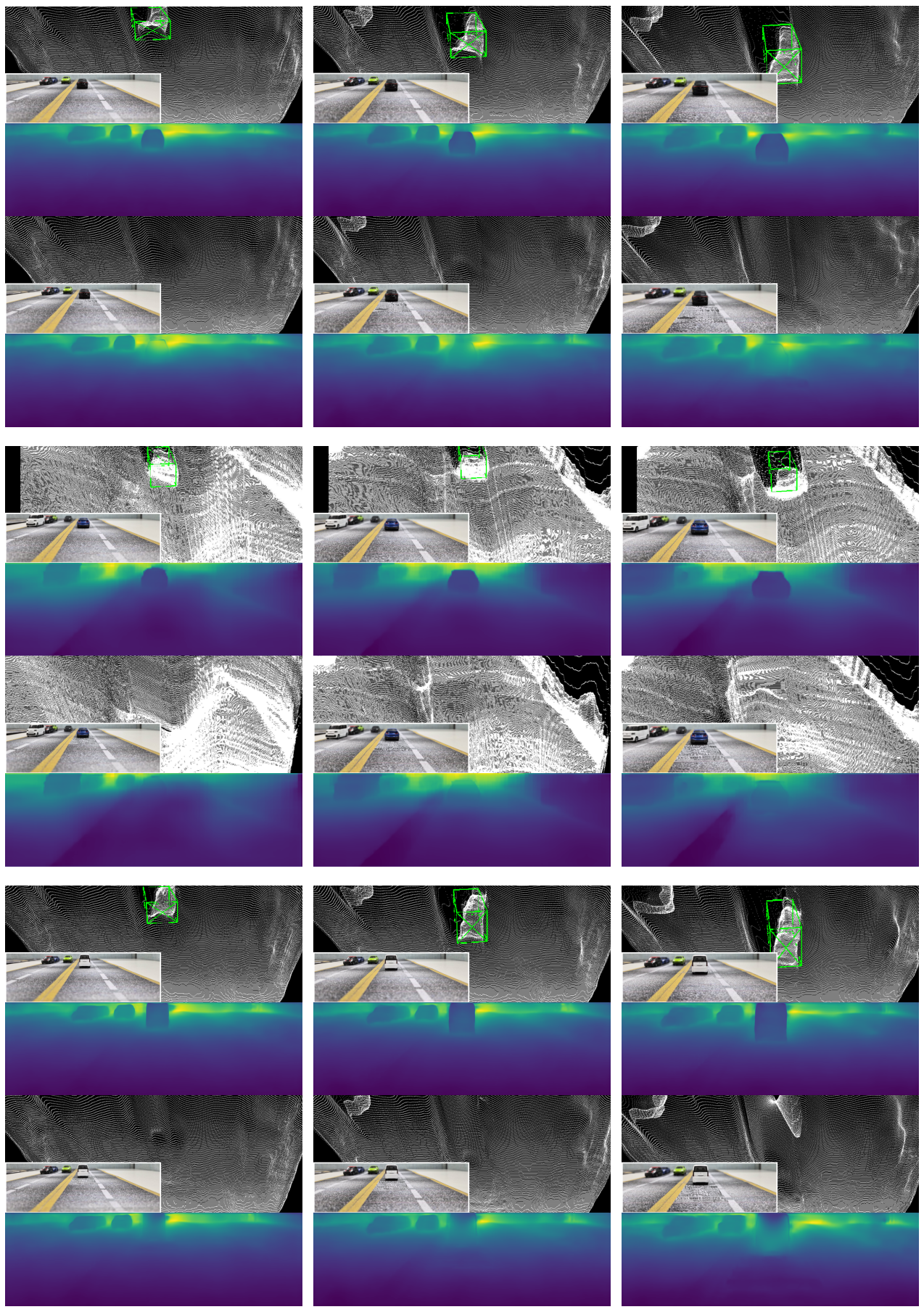

\centering

\newcommand{\specificphysicalframe}[4]{%
  \begin{subfigure}[b]{0.325\linewidth}
    \centering

    \includegraphics[width=\linewidth]
    {figure/real_world/target-specific/#1/Frame_#2_ben_pseudo_scene.pdf}\par

    \vspace{-1pt}
    \includegraphics[width=\linewidth]
    {figure/real_world/target-specific/#1/Frame_#2_ben_depth.pdf}\par

    \vspace{-1pt}

    \includegraphics[width=\linewidth]
    {figure/real_world/target-specific/#1/Frame_#2_adv_pseudo_scene.pdf}\par
    \vspace{-1pt}
    \includegraphics[width=\linewidth]
    {figure/real_world/target-specific/#1/Frame_#2_adv_depth.pdf}

    \if\relax\detokenize{#4}\relax
    \else
      \caption{#4}
      \label{fig:spec_#3_frame#2}
    \fi
  \end{subfigure}%
}

\specificphysicalframe{Benz}{1}{benz}{}\hfill
\specificphysicalframe{Benz}{3}{benz}{}\hfill
\specificphysicalframe{Benz}{5}{benz}{}

\par\vspace{4pt}

\specificphysicalframe{GT-R}{1}{gtr}{}\hfill
\specificphysicalframe{GT-R}{3}{gtr}{}\hfill
\specificphysicalframe{GT-R}{5}{gtr}{}

\par\vspace{4pt}

\specificphysicalframe{N-Box}{1}{nbox}{Frame \#1}\hfill
\specificphysicalframe{N-Box}{3}{nbox}{Frame \#2}\hfill
\specificphysicalframe{N-Box}{5}{nbox}{Frame \#3}

\caption{Physical evaluation under target-specific optimization. The top, middle, and bottom blocks correspond to the Mercedes-Benz EQS, Nissan GT-R, and Honda N-Box, respectively.}
\label{fig:physical_target_specific_frames}
\end{figure}

\section{Real-World Experiments}
\subsection{Target-agnostic Optimization}
\Cref{fig:physical_target_general_frames} presents target-agnostic results in three blocks, corresponding to the Mercedes-Benz EQS, Nissan GT-R, and Honda N-Box. In each block, the upper two rows show the benign scenario and the lower two rows show the adversarial scenario, each consisting of the pseudo-LiDAR point cloud and the predicted depth map. For all three physical vehicle models and all evaluated frames, the adversarial depth predictions remain close to the corresponding benign depth predictions, and the physical vehicle models remain distinguishable from the background. Consequently, each physical vehicle model forms a spatially distinct pseudo-LiDAR point cloud, allowing PointPillars \cite{lang2019pointpillars} to detect it and generate the green 3D bounding box, which corresponds to an ASR of $0\%$.

\subsection{Target-specific Optimization}
\Cref{fig:physical_target_specific_frames} presents the corresponding results under target-specific optimization, arranged in the same way. Across the three physical vehicle models and all evaluated frames, the adversarial depth predictions within the physical vehicle model region move closer to the spatially corresponding background depth predictions than under target-agnostic optimization. Consequently, each physical vehicle model becomes less distinguishable in the adversarial scenario and in the pseudo-LiDAR point cloud than in the benign scenario, and this background assimilation effect remains visible across the selected viewpoints and capture distances. Consequently, PointPillars fails to generate 3D bounding boxes for all three physical vehicle models across all frames, achieving an ASR of 100\%. However, because the N-Box occupies a larger image area, part of its structure remains distinguishable in both the adversarial scene and the pseudo-LiDAR point cloud, resulting in less complete background assimilation than the other two models.

\end{document}